%% file: main.tex
\documentclass[10pt,twocolumn,letterpaper]{article}

\usepackage{cvpr}      
\usepackage{cuted}
\usepackage{capt-of}
\definecolor{linkblue}{HTML}{1F4E9C}   
\usepackage{pifont}

\definecolor{cvprblue}{rgb}{0.21,0.49,0.74}
\usepackage[pagebackref,breaklinks,colorlinks,allcolors=cvprblue]{hyperref}
\usepackage{multirow}
\usepackage{algorithm}
\usepackage{algpseudocode}
\def\confName{CVPR}
\def\confYear{2027}

\title{InterWeave: Bring Human–Object Interactions into 3D Scenes via\\
Hierarchical Motion and Contact Generation}

\author{%
Yukang Gao\textsuperscript{1,2},
Xingyu Chen\textsuperscript{1,2},
Yi Gu\textsuperscript{1},
Yangchen Zhou\textsuperscript{1},
Hanyang Cao\textsuperscript{1}, \\
Fanghai Zhang\textsuperscript{1},
Ruoli Dai\textsuperscript{2},
Renjing Xu\textsuperscript{1,\(\dagger\)},
Lei Han\textsuperscript{2,\(\dagger\)}\\[0.5em]
\small\textsuperscript{1}HKUST(GZ) \quad
\textsuperscript{2}Noitom Robotics \\
\small\textsuperscript{\(\dagger\)}Corresponding author%
  \\[0.35em]
  {\small\textbf{Project page:} \url{https://gaoyukang33.github.io/InterWeave.web/}}
}

\begin{document}

\maketitle

\begin{strip}
  \centering
  \vspace{-5em}
  \includegraphics[width=\textwidth]{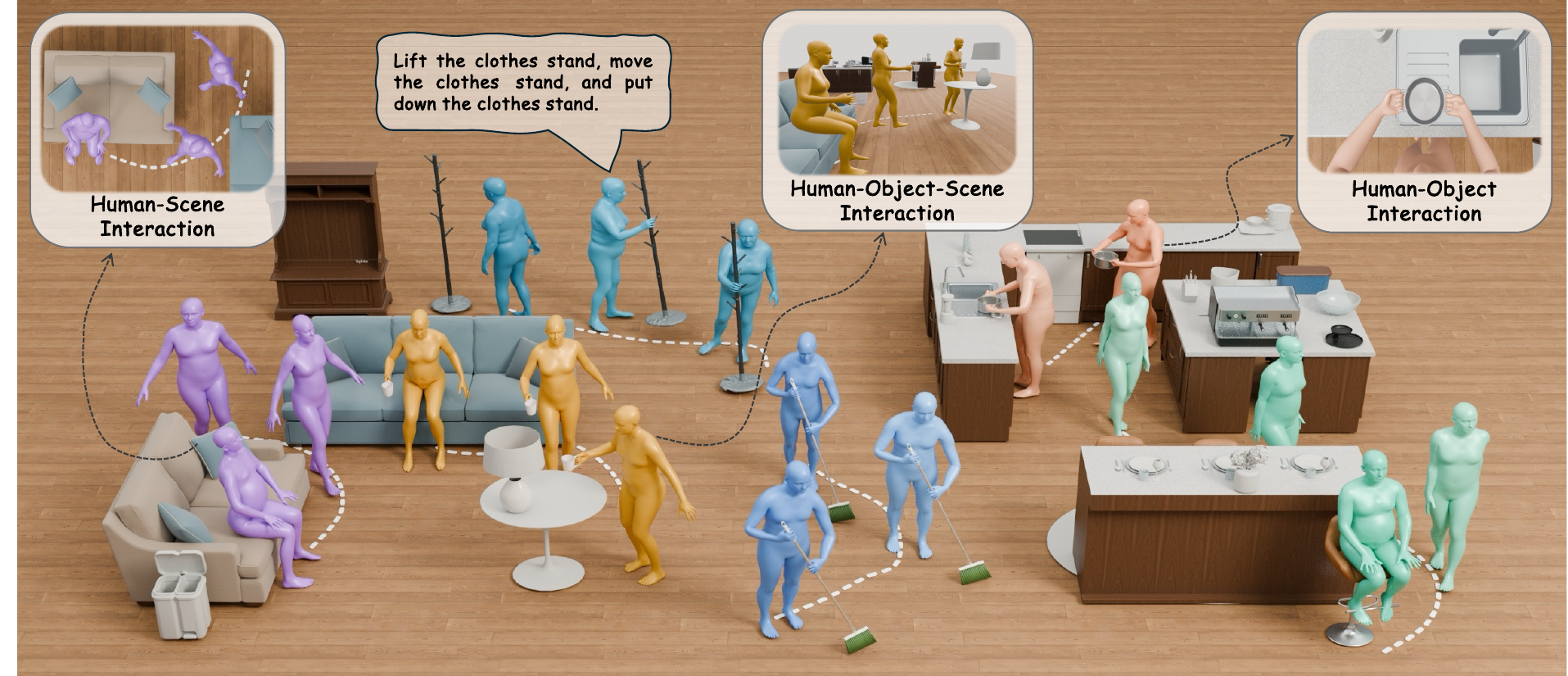}

  \captionsetup{hypcap=false}
  \captionof{figure}{\textbf{InterWeave} synthesizes coherent human--object--scene
interactions in complex indoor environments, enabling humans to navigate
obstacles, transport objects through free space, and maintain coordinated
full-body motion and articulated hand contact.}
  \label{fig:teaser}
  \vspace{-0.2cm}
\end{strip}

\input{sec/0_abstract}

\input{sec/1_intro}

\input{sec/2_related_work}

\input{sec/3_dataset}

\input{sec/4_method}

\input{sec/5_experiment}
\input{sec/6_conlcusion}

\section*{LLM Usage Statement}

The research questions, core ideas, and methodological design originated
from the authors. OpenAI's ChatGPT and Codex (using GPT-6.1-sol) were used
as assistive tools for pipeline inspection, experimental protocol
development, iterative method refinement, manuscript organization, and
language polishing. Dataset construction, implementation, annotation
processing, and experiments were conducted using author-developed
pipelines. All LLM-assisted content, methodological decisions, and
reported results were reviewed and validated by the authors, who take
full responsibility for the scientific content of this work.
{
    \small
    \bibliographystyle{ieeenat_fullname}
    \bibliography{main}
}

\input{sec/sup}

\end{document}

%% file: sec/0_abstract.tex
\begin{abstract}
Generating human-object-scene interactions (HOSI) requires coordinating
scene-scale navigation and object transport with fine-grained hand-object
contact. Existing human-object interaction (HOI) datasets capture detailed human-object motions without scene geometry, whereas human-scene interaction (HSI) datasets
lack articulated object manipulation, leaving paired supervision for both
capabilities scarce. We present \textbf{InterWeave}, a data and generation
framework for full-body HOSI synthesis with articulated hands in indoor
scenes. InterWeave voxelizes HOI swept volumes on a metric grid shared with indoor
scenes to enable geometry-aware scene grounding and continuous collision
verification, yielding 24 hours of motion (13,910 sequences) across 54 scenes. Building on this data, InterWeave decomposes generation across scene and contact scales. A global-to-local diffusion model first generates scene-compatible human and object trajectories together with body articulation from dynamic voxel observations. Given this coarse rollout, an object-centric refiner preserves the established
scene-level motion and jointly denoises only contact-related articulation and
a dense hand--surface relation field, using persistent surface anchors to
suppress contact drift over time. Experiments show that InterWeave consistently outperforms prior methods on HOSI
generation and transfers well to unseen scenes.
\end{abstract}

%% file: sec/1_intro.tex
\section{Introduction}
\label{sec:introduction}

Generating natural human motion involving movable-object manipulation, navigation through cluttered environments, and interaction with surrounding structures is central to embodied simulation, animation, and robotics. Unlike human-object interaction (HOI)~\cite{taheri2020grab,li2023object,diller2024cg,wu2025human,xu2025interact}, which focuses on how a person manipulates an object, or human-scene interaction (HSI)~\cite{hassan2021stochastic,zhao2022compositional,jiang2024autonomous,jiang2024scaling,wang2022humanise}, which focuses on how human motion conforms to static surroundings, human-object-scene interaction (HOSI) couples all three entities~\cite{yao2026hosig,zou2026infbagel,lei2026mamhoi,li2024controllable}. A plausible HOSI sequence must navigate around
obstacles, transport the object through free space, and maintain coordinated
full-body motion and articulated hand contact. These requirements operate at
different spatial and temporal scales, making HOSI more than a direct
combination of HOI and HSI.

Progress is first limited by the available supervision. Object-centric motion datasets provide detailed body and hand motions together with object trajectories~\cite{li2023object,taheri2020grab,lu2025humoto,xu2025interact,wang2026unleashing}, but typically record the interaction without an associated indoor environment. Conversely,
scene-aware motion datasets capture navigation and scene contact but do not
provide the dynamic-object and articulated-hand supervision. As a result,
models rarely observe how a captured manipulation should unfold under scene
support, surrounding obstacles, and changing object occupancy. Simply combining
the two data sources does not recover this missing coupling~\cite{yao2026hosig,lei2026mamhoi,zou2026infbagel}: the scene constrains
the joint human-object trajectory, while the moving object continually changes
the space available to the human.

HOSI generation also presents a pronounced modeling gap between scene-scale
coordination and contact-scale articulation. The former requires long-range
reasoning over human and object trajectories in scene geometry~\cite{jung2026decoupled}; the
latter requires precise, temporally stable relations between articulated hands
and the object surface~\cite{li2026pami,diller2024cg}. Treating both scales uniformly burdens a single model
with competing objectives. Moreover, unconstrained contact refinement can
disturb an otherwise valid navigation trajectory~\cite{wu2025human}, whereas a fixed coarse motion
cannot resolve detailed grasp geometry. An effective formulation should
therefore establish a feasible interaction at the scene scale and refine only
the motion components responsible for contact.

We introduce \textbf{InterWeave}, which constructs scene-grounded HOSI data and synthesizes full-body interactions in complex indoor scenes. Starting from object-centric HOI sequences~\cite{xu2025interact} and indoor
environments from scene-aware HSI datasets~\cite{jiang2024scaling,jiang2024autonomous},
we construct paired HOSI supervision by voxelizing human-object swept volumes
and scene occupancy on a shared metric grid~\cite{geng2025unihm}. This representation supports
efficient geometry-aware placement and continuous collision verification while
preserving the source interaction.  This procedure produces 24 hours of
scene-grounded HOSI motion, comprising 13,910 sequences across 54 indoor scenes.
The resulting data combines scene geometry, full-body motion, articulated hands,
and rigid object motion within a common spatial reference.

 On the generation side, InterWeave decomposes HOSI synthesis across scene and
contact scales. A global-to-local diffusion model first generates
scene-compatible human-object trajectories and full-body articulation from
dynamic voxel observations that capture both static obstacles and evolving
object occupancy. Conditioned on this coarse rollout, an object-centric
refiner preserves the established scene-level motion while updating upper-body
and hand articulation together. Rather than
representing contact with binary labels, the refiner jointly denoises motion
and a dense hand-surface relation field, while persistent object-local anchors
maintain consistent surface correspondence throughout sustained contact.

Extensive experiments demonstrate that InterWeave improves scene compatibility,
human--object coordination, and articulated hand--object contact over prior
methods, while generalizing to unseen indoor environments. Our contributions
are threefold: (\textbf{1}) a voxel-based construction pipeline that grounds
captured HOI motion in indoor scenes while preserving the original
human--object interaction, yielding 13,910 HOSI sequences totaling 24 hours
across 54 scenes; (\textbf{2}) an autoregressive global-to-local diffusion model
with dynamic voxel perception for generating scene-compatible human--object
motion over arbitrary durations; and (\textbf{3}) an object-centric contact refiner that jointly denoises
contact-related articulation and dense hand--surface relations, enabling
accurate and temporally stable articulated contact without disrupting the scene-level motion.

%% file: sec/2_related_work.tex
\section{Related Work}
\label{sec:related-work}

\noindent
\textbf{Human--Object Interaction Generation.}
The progress in human--object interaction (HOI) generation has been driven by
datasets covering whole-body grasping, rigid and articulated objects,
large-object manipulation, and multi-object activities, with supervision for
body and hand motion, object pose, geometry, and contact
~\cite{taheri2020grab,bhatnagar2022behave,xu2025interact,
huang2022intercap,li2023object,lu2025humoto,ji2026hiphi,fan2023arctic}.
Building on these resources, generative models condition on object geometry or
trajectories, jointly synthesize human and object motion, and improve
interaction fidelity through contact-aware representations, physical
correction, or sampling guidance
~\cite{diller2024cg,li2024controllable,wu2025human,xu2025interact,
wang2026unleashing,li2026pami,peng2025hoi,xu2023interdiff}. These advances
produce increasingly detailed and physically plausible manipulation, but most
methods omit the surrounding scene, leaving motion unconstrained by
scene geometry.

\noindent
\textbf{Human--Scene Interaction Generation.}
Human--scene interaction (HSI) generation has benefited from datasets that pair
human motion with 3D environments, covering navigation, body--scene contact,
long-horizon activities, and language annotations
~\cite{jiang2024scaling,hassan2019resolving,hassan2021stochastic,
jiang2024autonomous,zhao2022compositional,wang2022humanise}. Building on this
supervision, recent methods condition motion generation on geometric and
semantic scene representations to produce plausible behavior in cluttered
environments
~\cite{zhang2020place,wang2022humanise,hassan2021stochastic,
jiang2024scaling,jiang2024autonomous,zhao2023synthesizing,
hassan2021populating}. In this setting, objects are typically treated as fixed
parts of the environment, precluding the generation of coordinated human and
object motion.

\noindent
\textbf{Human--Object--Scene Interaction Generation.}
Recent HOSI methods extend scene-aware motion generation to movable objects.
Early approaches combine scene planning, navigation, grasp synthesis, and
interaction generation in modular pipelines~\cite{li2024controllable,wu2025human,yao2026hosig}. More recent models incorporate dynamic scene perception directly into unified or coarse-to-fine generators
~\cite{geng2025unihm,zou2026infbagel}. Concurrent systems use predicted
affordances or a shared scene state to coordinate scene reasoning with
specialized motion generators~\cite{lei2026mamhoi,li2026world2hosi}.
Despite improved scene compatibility, paired human-object-scene supervision
remains scarce; existing systems therefore often separate dexterous contact from
full-body generation or omit articulated hands. InterWeave addresses both scales
with scene-grounded HOSI data and contact-aware hierarchical generation.

%% file: sec/3_dataset.tex
\section{InterWeave Dataset}
\label{sec:dataset}

We construct InterWeave by pairing HOI motions from InterAct~\cite{xu2025interact}
with indoor scenes from TRUMANS and LINGO~\cite{jiang2024scaling,jiang2024autonomous}.
The resulting scene-grounded HOSI data combines full-body and articulated-hand
motion, object geometry and trajectories, and scene geometry in a common
spatial representation. The pipeline is summarized in Fig.~\ref{fig:dataset}.

\input{fig/dataset}

\subsection{Data Representation}
\label{sec:interweave-representation}

\noindent
\textbf{Motion and Scene Representation.} We represent each human-object-scene interaction instance as:
\begin{equation}
\mathcal X
=
\{(\mathcal H_t,\mathcal O_t,\mathcal S)\}_{t=1}^{T},
\label{eq:interweave-hosi-representation}
\end{equation}
where $t$ indexes the frame and $T$ denotes the clip length.
Human motion $\{\mathcal H_t\}_{t=1}^{T}$ is represented as a sequence
of parameterized human meshes using the SMPL-X model~\cite{pavlakos2019expressive}. Object motion
$\{\mathcal O_t\}_{t=1}^{T}$ is described by per-frame rigid poses
$\mathcal O_t=(\mathbf R_t^o,\mathbf t_t^o)\in SE(3)$, where
$\mathbf R_t^o$ and $\mathbf t_t^o$ denote the object rotation and
translation. The scene $\mathcal S$, shared across all frames, is encoded as a
binary Y-up occupancy grid
$\mathcal S\in\{0,1\}^{N_x\times N_y\times N_z}$ with
$2\,\mathrm{cm}$ voxels~\cite{jiang2024autonomous,jiang2024scaling}.  The human and object motions are synchronized at 30 FPS.

\input{table/dataset}

\input{fig/pipeline}

\noindent
\textbf{Motion Voxelization.} For each source HOI clip, we reconstruct the human and object
meshes $\mathbf V_t^h$ and $\mathbf V_t^o$. To recover geometry missed
by discrete temporal sampling, we interpolate adjacent frames
according to the maximum human or object vertex displacement. Solid voxelization at $2\,\mathrm{cm}$ followed by temporal union yields:
\begin{equation}
\mathcal V^q
=
\bigcup\nolimits_{\tau\in\widetilde{\mathcal T}}
\operatorname{Voxelize}_{\delta}(\mathbf V_\tau^q),
\quad q\in\{h,o\}.
\label{eq:trace-swept}
\end{equation}
where $\widetilde{\mathcal T}$ indexes the observed and interpolated
states and $\delta=2\,\mathrm{cm}$. Representing the motion and scene
on the same grid allows efficient evaluation of floor support and scene
collisions during placement.

\subsection{Scene-Aware Motion Augmentation}
\label{sec:scene-aware-augmentation}

Given a source HOI sequence and an indoor scene, we seek a geometrically
feasible placement of the complete interaction. We parameterize the placement
by a yaw rotation $\mathbf R_y(\theta)$ and a horizontal translation
$\mathbf d=[d_x,0,d_z]^\top$, which are applied jointly to the human and object
trajectories:
\begin{equation}
\mathbf V_t^{q\prime}
=
\mathbf R_y(\theta)\mathbf V_t^q+\mathbf d,
\qquad q\in\{h,o\},
\label{eq:trace-placement}
\end{equation}
where $\mathbf V_t^h$ and $\mathbf V_t^o$ denote the human and object vertices
at frame $t$. The shared rigid transform preserves the original articulation, temporal
structure, and relative human--object geometry, altering only the global
position and heading.

\noindent
\textbf{Placement Search and Verification.} To avoid exhaustive full 3D collision detection, we first use
height-stratified projections of the swept motion and scene occupancy to
propose candidate translations for each scene and yaw angle.  Candidates are
then filtered according to floor support and the richness of their surrounding
scene geometry, and finally verified against the full 3D obstacle grid using
the transformed human and object swept occupancies. We retain placements with
no scene collision, sufficient support, and diverse geometric context. Further
implementation details are provided in the supplementary material.

\noindent
\textbf{Annotations and Dataset Statistics.}
We apply the scene-aware augmentation to 3,584 HOI motions selected from
InterAct~\cite{xu2025interact} and 54 indoor scenes selected from TRUMANS and
LINGO~\cite{jiang2024scaling,jiang2024autonomous}. Contact annotations are
recomputed from object-relative hand and foot geometry after placement. The
resulting dataset contains 13,910 scene-grounded HOSI sequences totaling 24
hours, with human and object states, articulated hand motion, object geometry,
contact labels, language annotations, and scene geometry represented in a
common metric coordinate system. All placements derived from the same source
motion are assigned to the same data split to prevent leakage. 
Construction details are provided in the supplementary material.

%% file: fig/dataset.tex
\begin{figure}[t]
\centering
\includegraphics[width=1.0\linewidth]{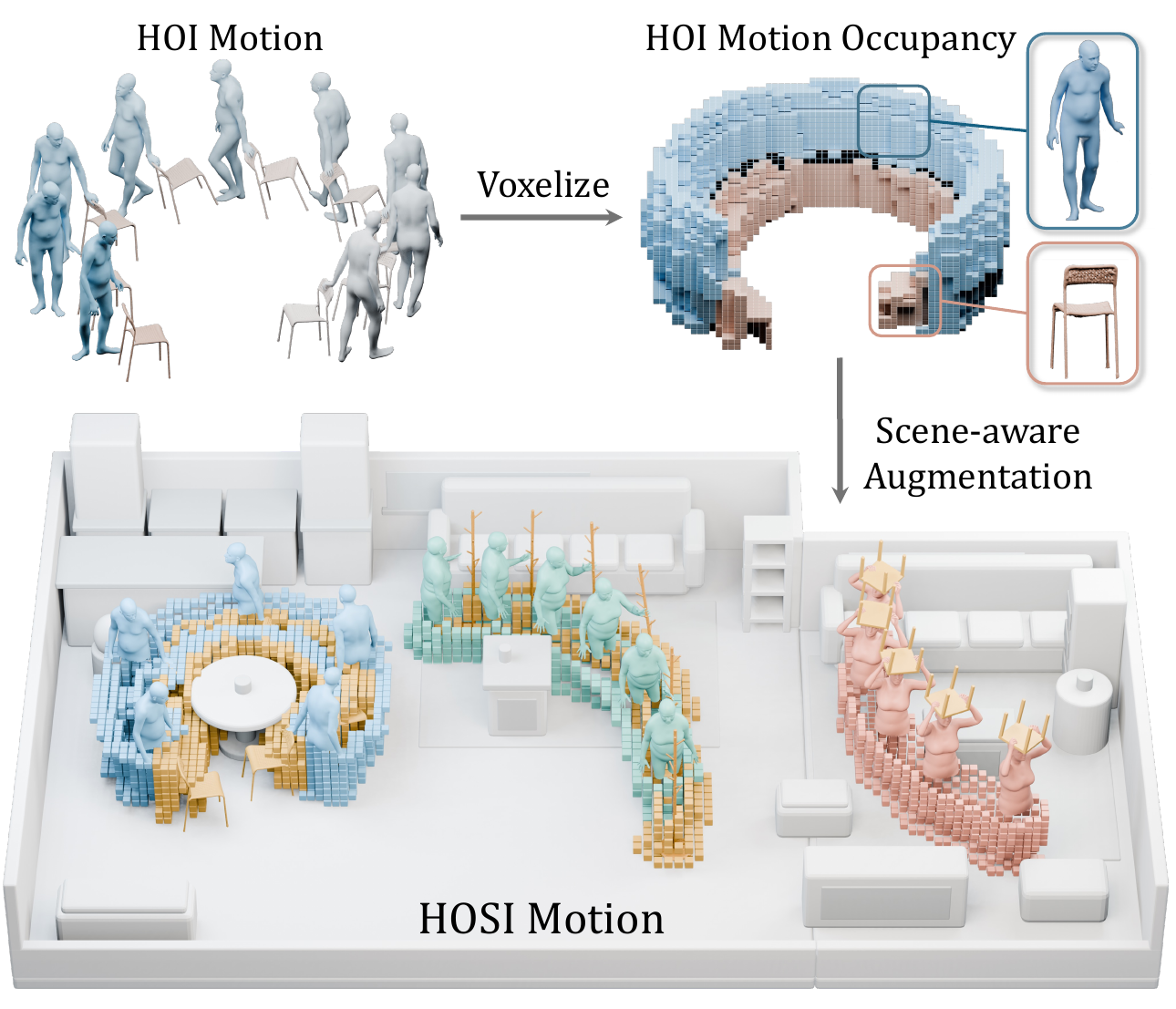}

\caption{\textbf{InterWeave HOSI data construction.}
We voxelize each HOI motion into swept human and object occupancy and place it
in compatible indoor scenes. This augmentation preserves the original
interaction while introducing diverse scene contexts.}
\label{fig:dataset} 
\vspace{-0.5cm}
\end{figure}

%% file: table/dataset.tex
\providecommand{\cmark}{\ding{51}}
\providecommand{\xmark}{\ding{55}}
\begin{table}[t]
\centering
\small
\setlength{\tabcolsep}{4pt}
\caption{\textbf{Comparison of 3D human interaction datasets.}
We report the availability of text, scene geometry, full-body motion,
articulated hands, and object annotations.}
\label{tab:trace-dataset-comparison}
\begin{tabular}{@{}l c c c c c@{}}
\toprule
Dataset & Text & Scene & Body & Hand & Object \\
\midrule
OMOMO~\cite{li2023object}
& \cmark & \xmark & \cmark & \xmark & \cmark \\
GRAB~\cite{taheri2020grab}
& \xmark & \xmark & \cmark & \cmark & \cmark \\
BEHAVE~\cite{bhatnagar2022behave}
& \xmark & \xmark & \cmark & \xmark & \cmark \\
HUMOTO~\cite{lu2025humoto}
& \cmark & \xmark & \cmark & \cmark & \cmark \\
InterAct~\cite{xu2025interact}
& \cmark & \xmark & \cmark & \cmark & \cmark \\
\midrule
SAMP~\cite{hassan2021stochastic}
& \xmark & \cmark & \cmark & \xmark & \xmark \\

LINGO~\cite{jiang2024autonomous}
& \cmark & \cmark & \cmark & \xmark & \xmark \\
\midrule
\textbf{InterWeave}
& \cmark & \cmark & \cmark & \cmark & \cmark \\
\bottomrule
\end{tabular}%

\vspace{-0.3cm}

\end{table}

%% file: fig/pipeline.tex
\begin{figure*}[t]
\centering
\includegraphics[width=1.0\linewidth]{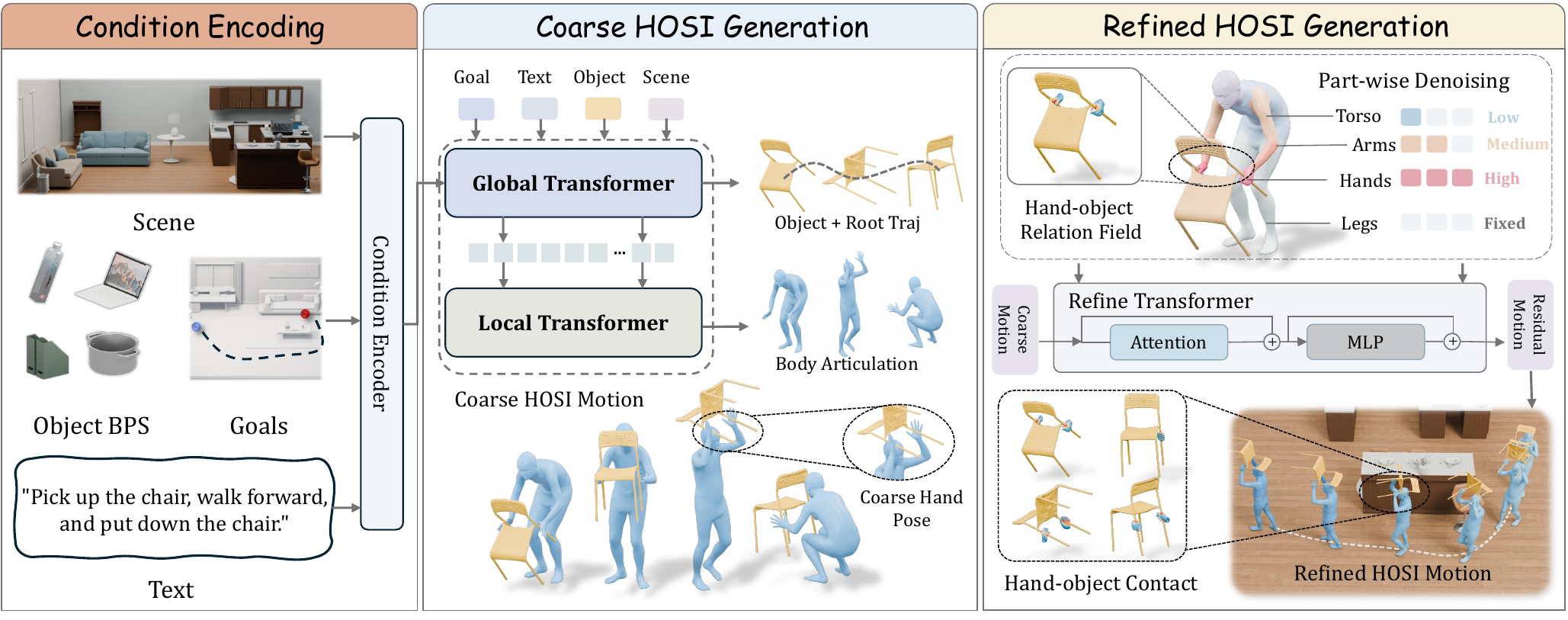}
\vspace{-0.6cm}
\caption{\textbf{Overview of InterWeave.}
Given a text instruction, scene and object geometry, and goals,
InterWeave synthesizes HOSI through scene-scale generation and contact-scale
refinement. A global-to-local diffusion model produces scene-compatible
human--object motion, while an object-centric refiner uses dense hand--surface
relations to improve articulated contact without disrupting the coarse rollout.}
\label{fig:pipeline} 
\vspace{-0.5cm}
\end{figure*}

%% file: sec/4_method.tex
\section{Method}
\subsection{Problem Formulation}
\label{sec:interweave-formulation}

\noindent
\textbf{Task Definition.}
Given a text instruction $\ell$, a 3D scene $\mathcal S$, the canonical
geometry $\mathcal Q$ of a movable object, and target locations
$\mathcal G=(\mathcal G_h,\mathcal G_o)$, we generate a coupled
human--object interaction sequence
\begin{equation}
\mathcal M
=
\{(\mathcal H_t,\mathcal O_t,\mathbf c_t)\}_{t=1}^{T},
\label{eq:trace-task}
\end{equation}
where $\mathcal H_t$ and $\mathcal O_t$ denote the human and object states,
respectively, and $\mathbf c_t\in\{0,1\}^{2}$ indicates left- and right-hand
contact with the object. The human target $\mathcal G_h\in\mathbb R^2$
specifies the final pelvis location on the ground plane, while
$\mathcal G_o\in\mathbb R^3$ specifies the final object position.

\noindent
\textbf{Human and Object Motion.}
Human motion $\{\mathcal H_t\}_{t=1}^{T}$ is parameterized by SMPL-X~\cite{pavlakos2019expressive}. At each frame, $\mathcal H_t$ comprises the root translation, 6D rotations for 22 body joints, and 30 articulated hand joints with 15 joints per hand. Object motion $\{\mathcal O_t\}_{t=1}^{T}$ is represented by rigid rotations and translations relative to the canonical object geometry $\mathcal Q$.

\noindent
\textbf{Input Conditions.}
The text instruction $\ell$ is encoded into a 768D CLIP feature~\cite{radford2021learning}. The scene $\mathcal S$ is
represented with voxel grids. We encode the object geometry $\mathcal Q$ using 1,024 Basis Point Set (BPS) displacement vectors~\cite{prokudin2019efficient}, denoted by $\mathbf B^o\in\mathbb R^{1024\times3}$. The human pelvis goal $\mathcal G_h\in\mathbb R^2$ and object goal
$\mathcal G_o\in\mathbb R^3$ specify the respective target positions,
and all input conditions are mapped to 512D tokens. The overall pipeline is illustrated in Fig.~\ref{fig:pipeline}.

\subsection{Scene-Aware Coarse Interaction Generation}
\label{sec:interweave-coarse}

Generating a coarse HOSI sequence requires scene-scale coordination of the human and object together with body articulation. We address these coupled objectives with a global-to-local diffusion model that first establishes the global human and object trajectories and then generates the local body motion conditioned on them~\cite{jung2026decoupled,rempe2026kimodo,zhao2026ardy}.

\noindent
\textbf{Coarse Motion Representation.}
We decompose coarse human-object motion into global trajectories and
local body articulation. Each frame is represented as
$\mathbf x_t=[\mathbf x_t^g;\mathbf x_t^\ell]\in\mathbb R^{227}$.
The global component $\mathbf x_t^g\in\mathbb R^{18}$ encodes the
3D translations and 6D rotations of the human root and object.
The local component $\mathbf x_t^\ell\in\mathbb R^{209}$ comprises
27 joint positions relative to the root and expressed in its heading
frame, parent-relative 6D rotations of 21 body joints, and two
hand--object contact channels.
During denoising, the local branch conditions on the predicted global
motion to generate the corresponding body articulation and contact.

\noindent
\textbf{Dynamic Local Scene Perception.}
The relative geometry between the human, manipulated object, and
surrounding scene changes throughout an HOSI sequence, making a single
static scene feature insufficient. Following prior methods~\cite{zou2026infbagel}, we extract local voxel crops at the current, intermediate, and goal states from the $2\,\mathrm{cm}$ scene grid, updating dynamic observations using the motion predicted at the preceding denoising step. Each crop is represented as
$\mathcal S_t^{\mathrm{loc}}\in\{0,1,2,3\}^{32\times32\times32}$. Its four mutually exclusive states denote free space, static scene geometry, dynamic object occupancy, and scene-object overlap, respectively. This encoding separates traversable space, static obstacles, dynamic occupancy, and object-scene collision regions for scene-aware motion generation. Each crop is partitioned into $8^3$ voxel patches and processed by a ViT~\cite{dosovitskiy2020image}.

\noindent
\textbf{Global-to-Local Denoising.}
The coarse generator factorizes each denoising step into global trajectory
prediction and local pose synthesis~\cite{rempe2026kimodo,jung2026decoupled}. Both branches share the language, scene,
object, and goal encoders, while using separate transformer denoisers. At
diffusion step $n$, the global branch observes the complete noisy sequence and
predicts the clean human-root and object trajectories:
\begin{equation}
\widehat{\mathbf X}_0^g
=
\{(\widehat{\mathbf r}_t,\widehat{\boldsymbol\rho}_t,
\widehat{\mathbf o}_t,\widehat{\boldsymbol\omega}_t)\}_{t=1}^{T}
\in\mathbb R^{T\times18},
\label{eq:trace-global-local}
\end{equation}
where $(\widehat{\mathbf r}_t,\widehat{\boldsymbol\rho}_t)$ and
$(\widehat{\mathbf o}_t,\widehat{\boldsymbol\omega}_t)$ encode the
translation and 6D rotation of the human root and object, respectively. We then convert the predicted trajectories into a
14D root-centric descriptor containing root velocity, yaw change,
root height, and the object pose relative to the human root. Conditioned on
this descriptor, the local branch denoises the local motion state to recover
the body pose and hand--object contact.

\input{fig/exp_1}

\noindent
\textbf{Coarse Motion Learning.}
To generate interactions of arbitrary length, we apply the coarse model
autoregressively over fixed length windows~\cite{jiang2024autonomous,jiang2024scaling,zou2026infbagel}. During training, the first two
frames of each window are fixed to a clean motion prefix. At inference, the
last two predicted frames of one window form the prefix for the next. Within
each window, the two branches jointly predict the clean motion
$\widehat{\mathbf X}_0=[\widehat{\mathbf X}_0^g;
\widehat{\mathbf X}_0^\ell]$. We optimize the coarse generator using
\begin{equation}
\begin{aligned}
\mathcal L_{\mathrm{coarse}}
={}&\mathcal L_{\mathrm{rec}}
+\lambda_{\mathrm{FK}}\mathcal L_{\mathrm{FK}}
+\lambda_{\mathrm{HOI}}\mathcal L_{\mathrm{HOI}}\\
&+\lambda_{\mathrm{geo}}\mathcal L_{\mathrm{geo}}
+\lambda_{\mathrm{temp}}\mathcal L_{\mathrm{temp}}.
\end{aligned}
\label{eq:trace-coarse-loss}
\end{equation}
The reconstruction loss $\mathcal L_{\mathrm{rec}}$ supervises the human
pose, contact states, and rigid object motion. The forward kinematics loss
$\mathcal L_{\mathrm{FK}}$ enforces kinematic consistency~\cite{li2024controllable}, while
$\mathcal L_{\mathrm{HOI}}$ preserves wrist to object relations and contact
distances. The geometry loss $\mathcal L_{\mathrm{geo}}$ constrains object keypoints and scene penetration, and the temporal loss
$\mathcal L_{\mathrm{temp}}$ regularizes object velocity and foot sliding.

\subsection{Object-Centric Contact Generation}
\label{sec:trace-refinement}

The coarse rollout determines the scene-level trajectory but provides
only sparse hand--object contact cues. Refining the full pose may
disrupt an otherwise valid trajectory~\cite{wu2025human}. We therefore freeze the root
and lower body, and refine only the upper body, articulated hands,
and object pose residuals.

\noindent
\textbf{Object-Local Relation Field.}
Binary contact labels indicate when contact occurs but do not describe the
underlying hand--surface geometry. We represent each hand using one palm and
five fingertip sites, yielding 12 semantic sites in total, and sample $K=256$
points from the canonical object surface. At frame $t$, their pairwise
relations form
\begin{equation}
\mathcal R_t
=
[\mathbf D_t^{h\to o},\,\mathbf A_t,\,\mathbf C_t]
\in\mathbb R^{12\times K\times5},
\label{eq:trace-relation-field}
\end{equation}
where the three components encode relative offset, normal displacement, and
proximity, respectively. Let $\mathbf p_{t,i}$ denote hand site $i$ in the object frame and $\mathbf q_j$
denote surface sample $j$. Their relative offset,
$\mathbf D_t^{h\to o}(i,j)=\mathbf q_j-\mathbf p_{t,i}$, captures both the
direction and distance from the hand site to the sampled surface point. Given
the outward unit normal $\mathbf n_j$ at $\mathbf q_j$, the signed normal
displacement is defined as
$\mathbf A_t(i,j)=\mathbf n_j^\top\mathbf D_t^{h\to o}(i,j)$, distinguishing
normal separation from tangential displacement. The final component, $\mathbf C_t(i,j)$, applies a smooth distance-based
mapping to weight nearby hand--surface pairs, allowing the model to capture
contact geometry before physical contact occurs~\cite{jiang2021hand,li2023gendexgrasp}.
 All components are defined in the
object frame and are therefore independent of its global pose. The exact proximity mapping is
provided in the supplementary material.

\noindent
\textbf{Persistent Contact Anchors.}
The relation field captures instantaneous hand--surface geometry but not
temporal correspondence to the same surface region. For each contact episode,
we locate the frame where an active hand site is closest to the object in the
coarse rollout $\mathbf X^c$ and assign the nearest surface sample as an
object-local anchor. Fixed throughout the episode and overlapping windows,
this anchor defines a consistency loss that suppresses contact drift while
allowing the surrounding articulation to adapt.

\noindent
\textbf{Part-Aware Relation and Motion Denoising.} Given the coarse rollout $\mathbf X^c$, the refiner keeps the root and
lower-body motion fixed while jointly denoising the upper-body corrections,
articulated hand motion, object pose residuals, and the object-local relation
field. The resulting clean state is
\begin{equation}
\mathbf X_0^r
=
[\Delta\boldsymbol\theta^u;
 \Delta\mathbf o;
 \boldsymbol\theta^{\mathrm{hand}};
 \mathcal R],
\label{eq:trace-joint-refinement}
\end{equation}
where $\Delta\boldsymbol\theta^u$ denotes rotation residuals for 13 upper-body
joints, and
$\Delta\mathbf o=[\Delta\mathbf t^o;\Delta\boldsymbol\theta^o]$ denotes
residual corrections to the object pose. The articulated hands are represented by the 6D rotations
$\boldsymbol\theta^{\mathrm{hand}}$ of 30 hand joints, and $\mathcal R$ is the
relation field defined in Eq.~\eqref{eq:trace-relation-field}. Predicting these
components together allows the hand--surface geometry to guide
contact-related articulation while retaining the scene-level motion structure. To provide greater flexibility for contact refinement without destabilizing
the established scene-level motion, we adopt group-specific noise schedules
within a single diffusion process~\cite{wang2026unleashing}. The upper-body and object groups follow the base schedule, whereas stronger
perturbations are applied to the hand and relation groups to permit larger
contact corrections. The hand and relation groups share the same diffusion
timestep, $n_\rho=n_h$, so that contact geometry remains synchronized with
hand articulation throughout denoising. The refiner is trained directly on Stage-I rollouts generated
autoregressively after the two-frame prefix, exposing it to the accumulated
errors encountered at inference. We optimize the refiner with
\begin{equation}
\mathcal L_{\mathrm{ref}}
=
\mathcal L_{\mathrm{state}}
+\lambda_{\mathrm{rel}}\mathcal L_{\mathrm{rel}}
+\lambda_{\mathrm{anc}}\mathcal L_{\mathrm{anc}}
+\lambda_{\mathrm{geo}}\mathcal L_{\mathrm{geo}} .
\label{eq:trace-refinement-loss}
\end{equation}
Here, $\mathcal L_{\mathrm{state}}$ supervises the editable motion variables
and their temporal consistency. $\mathcal L_{\mathrm{rel}}$ aligns the
predicted relation field with both its ground truth and the geometry recovered
from the refined motion, while also regularizing contact topology and sliding.
The anchor loss $\mathcal L_{\mathrm{anc}}$ maintains persistent surface
correspondence, and $\mathcal L_{\mathrm{geo}}$ penalizes contact gaps and
hand--object or scene penetration. Training details are provided in the supplementary material.

%% file: fig/exp_1.tex
\begin{figure*}[t]
\centering
\includegraphics[width=1.0\linewidth]{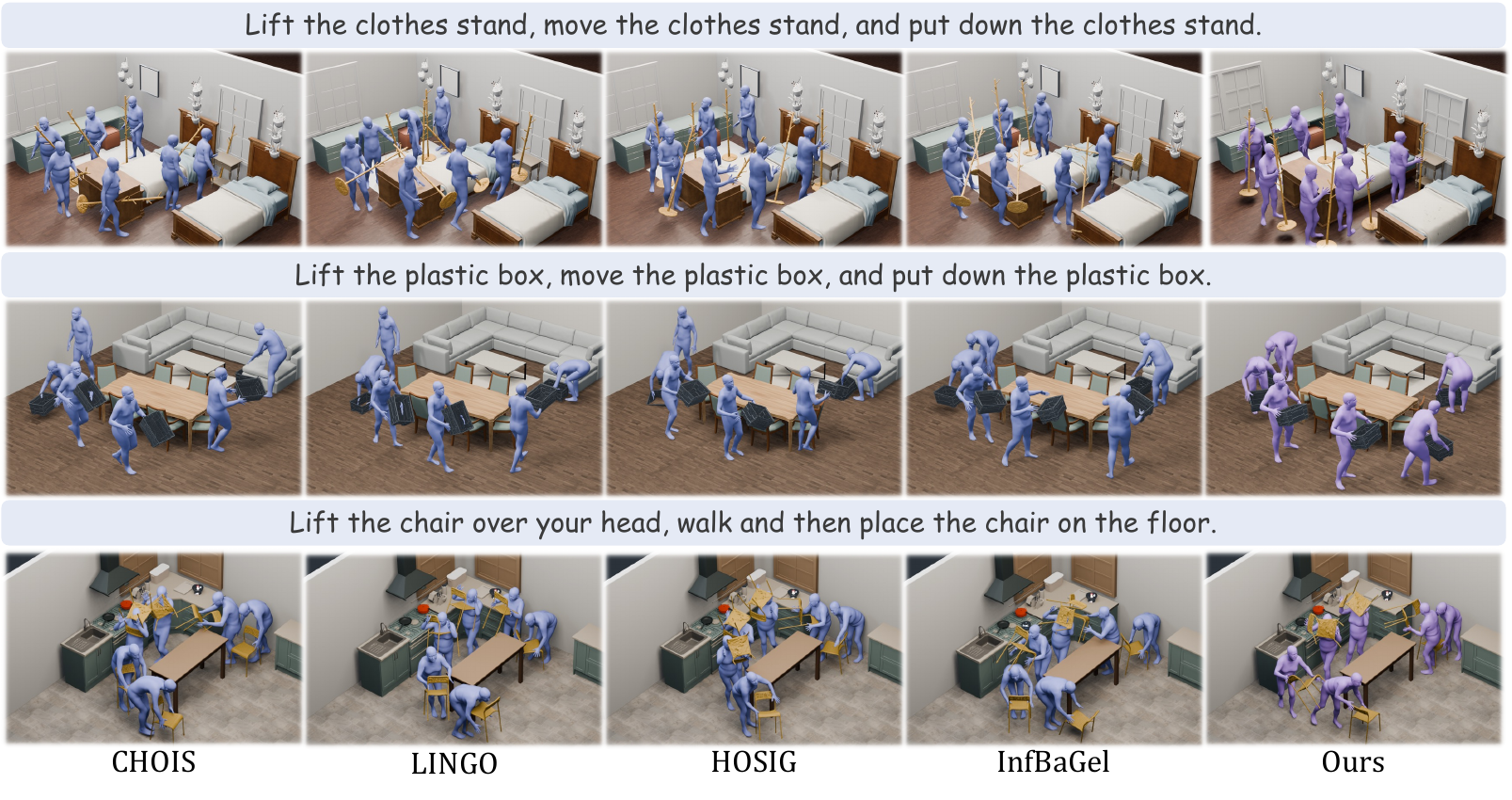}
\vspace{-0.8cm}
\caption{\textbf{Qualitative comparison of HOSI generation.}
Each row compares motions generated from CHOIS~\cite{li2024controllable}, LINGO~\cite{jiang2024autonomous}, HOSIG~\cite{yao2026hosig}, InfBaGel~\cite{zou2026infbagel}, and InterWeave. InterWeave produces coherent human--object transport while respecting
the surrounding scene geometry, whereas competing methods exhibit scene
collisions or inaccurate task completion.}
\label{fig:exp_1} 
\vspace{-0.6cm}

\end{figure*}

%% file: sec/5_experiment.tex
\section{Experiments}
\label{sec:experiments}

\subsection{Experimental Setup}
\label{sec:experimental-setup}

\noindent
\textbf{Dataset.} We construct a HOSI evaluation set comprising 300 tasks with six
manipulable object categories across 50 indoor scenes from TRUMANS and
LINGO~\cite{jiang2024scaling,jiang2024autonomous}. All evaluation scenes are excluded from training,
including scene-grounded data augmentation. For each task, we pair an initial human--object state, object
geometry, and language instruction from InterWeave with a suitable goal
configuration in the scene. Goals are selected to be feasible for the
manipulated object and surrounding geometry.

\noindent \textbf{Baseline.}
To the best of our knowledge, no existing method jointly models
scene-aware human-object motion generation and articulated contact
refinement. We therefore select representative baselines under two complementary
evaluation settings. At the body level, we compare InterWeave with
LINGO~\cite{jiang2024autonomous}, CHOIS~\cite{li2024controllable},
InfBaGel~\cite{zou2026infbagel}, HOSIG~\cite{yao2026hosig}, and
HOIFHLI~\cite{wu2025human}. Since LINGO, CHOIS, InfBaGel, and the first
stage of InterWeave do not synthesize articulated finger motion, their hands
remain in a fixed zero pose. For a consistent body-level comparison, we
likewise reset the finger rotations generated by HOSIG, HOIFHLI, and the
full InterWeave model to the same zero pose before computing the metrics,
while retaining their generated body, wrist, and object motion. At  finger level, we use the complete outputs with articulated hands and
compare InterWeave with HOSIG~\cite{yao2026hosig} and HOIFHLI~\cite{wu2025human}, the two baselines that explicitly
generate finger motion. All methods are initialized from the same
human-object state and retrained on the same InterWeave dataset while
retaining their native conditioning interfaces. We adapt LINGO to our
setting by conditioning it on object geometry and the object goal and adding
a rigid object-motion prediction head, following the extension described in LINGO~\cite{jiang2024autonomous} and the implementation adopted by HOSIG~\cite{yao2026hosig}.

\input{table/exp_1}
\noindent \textbf{Metrics.} We evaluate HOSI generation at both body and finger levels. At the body level, \emph{Task completion.} $T_h$ and $T_o$ are the final human-to-goal and
object-to-goal distances in centimeters. A task contributes to
the joint success rate $S_{\%}$ when both distances are below
$10\,\mathrm{cm}$~\cite{zou2026infbagel}. \emph{Motion quality.} Foot sliding (FS) measures unintended foot displacement
during ground contact and is reported in centimeters~\cite{li2024controllable}. \emph{Interaction quality.} For human--object interaction, we report the
percentage of frames with valid contact ($C_{\%}$) and accumulated penetration
depth ($P_{\mathrm{body}}$), measured
in meters~\cite{zou2026infbagel}. For human--scene and
object--scene interactions, we report the mean and maximum per-frame
penetration-depth sums, $P_{\mathrm{mean}}$ and $P_{\mathrm{max}}$ in meters, and the
percentage of penetrating frames, $P_{f\%}$~\cite{zhao2023synthesizing}. At finger level, contact coverage (CC) measures the percentage of hand points within $[-2,2]\,\mathrm{mm}$ of the object surface, and intersection
volume (IV) measures the overlap between the hand and object meshes in
$\mathrm{cm}^3$~\cite{wu2025human}. Motion deviation (MDev) measures hand–object motion discrepancy during geometry-detected stable contact and is reported in millimeters~\cite{xue2025guiding}. Contact intervals and surface pairs are computed from generated geometry for all methods.

\subsection{Results}
\label{sec:main-results}

\noindent
\textbf{Body-level Comparison.}
We compare the coarse generator (\emph{Stage I}) with the full model, which
applies the refiner to the same rollout. 
Figure~\ref{fig:exp_1} presents three representative examples from the evaluation set. Each example involves a multi-stage interaction spanning object lifting, transport, and placement, with sequence lengths of 149, 212, and 157 frames, respectively, at 30 FPS.
As shown in Table~\ref{tab:hosi-main-comparison}, InterWeave achieves
the strongest overall task completion, reaching a success rate of $90.67\%$. Although LINGO yields slightly lower human error,
its large object error limits its success rate to 55.67\%, revealing weak
coordination between navigation and object transport. The
refiner  improves contact and reduces human--object penetration
by 13.4\%. InterWeave
also performs best across all scene-penetration metrics, reducing mean
object--scene penetration by $55.9\%$ over the strongest baseline. These
results demonstrate improved interaction accuracy and scene compatibility.

\input{table/exp_2}

\input{table/exp_3}

\noindent
\textbf{Finger-level Comparison.}
As shown in Table~\ref{tab:finger-aware-comparison}, InterWeave outperforms
both articulated-hand baselines across all contact metrics. Compared with HOIFHLI, the
strongest baseline, it improves contact coverage from $8.36\%$ to $10.84\%$
while reducing intersection volume by $27.5\%$. This joint improvement shows
that the additional contact does not arise from excessive hand--object
penetration. It also reduces MDev by 44.0\%, indicating more consistent
hand--object motion during sustained contact.
These results
demonstrate the benefit of jointly modeling articulated hand motion and
object-local contact geometry.

\input{fig/exp_2}

\subsection{Ablation Studies}
\label{sec:ablations}

\noindent
\textbf{Scene-Grounded Data Construction.}
To isolate the effect of scene grounding, we construct two matched training
sets from the same 3,584 source motions~\cite{xu2025interact}, using InfBaGel-style pseudo
occupancy~\cite{zou2026infbagel} or our scene placements.
Unlike the main experiments, each set contains only one sequence per
source motion, without repeated placements across scenes.
We train a separate Stage-I model on each set under identical settings. As shown in
Table~\ref{tab:data-construction-ablation}, our construction increases success
from $75.67\%$ to $82.33\%$ and reduces object endpoint error from $5.10$ to
$4.55$\,cm. It further reduces mean object--scene penetration by $31.9\%$
while preserving motion and contact quality, demonstrating the benefit of
training with indoor geometry.

\noindent
\textbf{Dynamic Scene Encoding.}
To isolate dynamic scene encoding (DSE), we replace the temporally indexed four-state voxel crops with
static binary occupancy while keeping the crop locations, encoder, and other
conditions fixed. This variant preserves nearby static geometry but removes
dynamic object occupancy and scene--object overlap. Without DSE, task success
drops from $89.33\%$ to $74.33\%$, while mean object--scene penetration more
than doubles. Object-goal accuracy and collision frequency also deteriorate,
showing that evolving occupancy is essential for transporting objects through
constrained scenes.

\noindent
\textbf{Relation Field and Persistent Anchors.}
We separate relation supervision from explicit relation denoising.
\textit{w/o Relation Field} removes the relation state, prediction head,
and losses while retaining persistent anchors.
\textit{w/o Relation Denoising} retains motion-derived relation
supervision and anchors, but removes the relation field from the diffusion state.
Relation supervision improves all metrics over removing the relation field, while
explicit relation denoising further raises CC from 9.67\% to 10.84\%
and reduces MDev from 9.03 to 7.96 mm. This progression confirms that
geometric supervision and joint relation--motion denoising provide
complementary benefits. \textit{w/o Persistent Anchors} retains the complete relation field but removes the
anchor embeddings and consistency loss. MDev consequently increases
from 7.96 to 11.48 mm, whereas CC and IV change less substantially.
The relation field therefore improves frame-wise contact geometry, while
persistent anchors improve temporal hand--object consistency during sustained
contact episodes.

\noindent
\textbf{Refinement Scope and Noise Scheduling.}
The \textit{Full-Body Refinement} variant additionally updates the root
and lower body. It gains only 0.13 percentage points in CC, while lowering
task success by one point and worsening penetration, MDev, and foot sliding,
supporting refinement of contact-relevant components only. For hand--relation
noise, we shift the cumulative signal coefficient as
$\bar{\alpha}^{(s)}_n=\sigma(\operatorname{logit}(\bar{\alpha}_n)+s)$,
where a more negative $s$ applies stronger perturbation; the upper-body and
object groups retain the base schedule. \textit{Shared Noise Level} uses a
common timestep, whereas $s=0$ uses group-specific timesteps with synchronized
hand and relation variables. Increasing perturbation to $s=-1$ improves all
contact metrics and reduces MDev from 9.31 to 7.96 mm, while $s=-2$ increases
it to 8.91 mm. We therefore use $s=-1$ in the final Stage-II model.

%% file: table/exp_1.tex
\providecommand{\tabtodo}{\textcolor{red}{\bfseries ?}}
\begin{table*}[t]
\centering
\caption{\textbf{Body-level HOSI generation and component analysis.}
All methods are evaluated on identical goal-conditioned tasks in held-out
scenes. Stage I denotes coarse generation, whereas Stage II includes contact
refinement. The lower block analyzes dynamic scene encoding (DSE) and
full-body refinement (FBR), which additionally updates the root and lower body.
}
\vspace{-0.1cm}
\label{tab:hosi-main-comparison}
\small
\setlength{\tabcolsep}{3.4pt}
\renewcommand{\arraystretch}{1.08}
\resizebox{\textwidth}{!}{%
\begin{tabular}{@{}l*{12}{c}@{}}
\toprule
\multirow{2}{*}{Method}
& \multicolumn{3}{c}{Task Completion}
& \multicolumn{1}{c}{Motion Quality}
& \multicolumn{2}{c}{HO Interaction}
& \multicolumn{3}{c}{HS Penetration}
& \multicolumn{3}{c}{OS Penetration} \\
\cmidrule(lr){2-4}
\cmidrule(lr){5-5}
\cmidrule(lr){6-7}
\cmidrule(lr){8-10}
\cmidrule(lr){11-13}
& $T_h\downarrow$ & $T_o\downarrow$ & $S_{\%}\uparrow$
& FS$\downarrow$
& $C_{\%}\uparrow$ & $P_{\mathrm{body}}\downarrow$
& $P_{\mathrm{mean}}\downarrow$ & $P_{\mathrm{max}}\downarrow$ & $P_{f\%}\downarrow$
& $P_{\mathrm{mean}}\downarrow$ & $P_{\mathrm{max}}\downarrow$ & $P_{f\%}\downarrow$ \\
\midrule

LINGO~\cite{jiang2024autonomous}
& \textbf{3.28} & 17.64 & 55.67
& 0.48 & 61.27 & 4.82
& 4.87 & 76.85 & 31.74
& 24.86 & 196.72 & 31.85 \\

CHOIS~\cite{li2024controllable}
& 7.16 & 5.83 & 61.33
& 0.37 & 79.64 & 3.56
& 12.68 & 264.39 & 47.26
& 13.57 & 121.46 & 24.38 \\

InfBaGel~\cite{zou2026infbagel}
& 5.92 & 6.72 & 81.00
& \textbf{0.21} & 83.47 & 2.71
& 4.12 & 53.62 & 30.58
& 8.26 & 79.54 & 19.67 \\

HOSIG~\cite{yao2026hosig}
& 4.36 & 4.23 & 83.67
& 0.29 & 90.18 & 2.88
& 4.45 & 117.28 & 24.63
& 16.83 & 158.92 & 26.14 \\

HOIFHLI~\cite{wu2025human}
& 4.13 & 4.62 & 84.33
& 0.26 & 91.07 & 2.97
& 5.81 & 93.87 & 31.49
& 10.64 & 110.55 & 23.19 \\

\midrule

InterWeave (Stage I) w/o DSE
& 4.03 & 4.69 & 74.33
& 0.28 & 86.16 & 2.62
& 4.01 & 52.16 & 32.67
& 8.76 & 78.91 & 18.51 \\

InterWeave (Stage I)
& 3.54 & 3.91 & 89.33
& 0.24 & 88.26 & 2.76
& 3.94 & 51.84 & 24.31
& 4.31 & 74.60 & 13.42 \\

InterWeave (Stage II) w/ FBR
& 3.72 & 3.46 & 89.67
& 0.31 & \textbf{94.88} & 2.51
& 4.23 & 57.68 & 27.56
& 3.97 & 68.41 & 12.63 \\

\textbf{InterWeave (Stage II)}
& 3.54 & \textbf{3.37} & \textbf{90.67}
& 0.24 & 94.63 & \textbf{2.39}
& \textbf{3.81} & \textbf{49.91} & \textbf{24.23}
& \textbf{3.64} & \textbf{62.30} & \textbf{11.35} \\

\bottomrule
\end{tabular}%
}
\vspace{-0.3cm}
\end{table*}

%% file: table/exp_2.tex
\providecommand{\tabtodo}{\textcolor{red}{\bfseries ?}}

\begin{table}[t]
\centering
\caption{\textbf{Finger-level contact comparison and ablation.}
We evaluate frame-wise contact geometry using CC and IV, and temporal
hand--object consistency using MDev.}
\label{tab:finger-aware-comparison}
\vspace{-0.1cm}
\scriptsize
\setlength{\tabcolsep}{3.5pt}
\renewcommand{\arraystretch}{1.08}
\resizebox{\columnwidth}{!}{%
\begin{tabular}{@{}llccc@{}}
\toprule
Setting & Configuration
& CC (\%)$\uparrow$
& IV ($\mathrm{cm}^3$)$\downarrow$
& MDev (mm)$\downarrow$ \\
\midrule
\multirow{2}{*}{Baselines}
& HOIFHLI~\cite{wu2025human}
& 8.36 & 13.28 & 14.21 \\
& HOSIG~\cite{yao2026hosig}
& 7.42 & 16.85 & 16.37 \\
\cmidrule(lr){2-5}

\multirow{3}{*}{Relation}
& w/o Relation Field
& 8.91 & 12.41 & 10.26 \\
& w/o Relation Denoising
& 9.67 & 10.93 & 9.03 \\
& w/o Persistent Anchors
& 10.11 & 10.08 & 11.48 \\
\cmidrule(lr){2-5}

Scope
& Full-Body Refinement
& \textbf{10.97} & 9.89 & 8.36 \\
\cmidrule(lr){2-5}

\multirow{4}{*}{Noise}
& Shared Noise Level
& 9.34 & 11.47 & 9.77 \\
& $s=0$
& 9.76 & 10.92 & 9.31 \\
& $s=-0.5$
& 10.28 & 10.17 & 8.42 \\
& $s=-2$
& 10.43 & 10.26 & 8.91 \\

\midrule

\multicolumn{2}{@{}l}{\textbf{InterWeave (Stage II, $s=-1$)}}
& 10.84 & \textbf{9.63} & \textbf{7.96} \\

\bottomrule
\end{tabular}%
}
\vspace{-0.5cm}
\end{table}

%% file: table/exp_3.tex
\providecommand{\tabtodo}{\textcolor{red}{\bfseries ?}}
\begin{table*}[t]
\centering
\caption{\textbf{Ablation of scene-grounded data construction.}
We train the same Stage-I model using InfBaGel-style pseudo occupancy or our
real-scene placements. All other training and evaluation settings are
fixed.}
\vspace{-0.2cm}
\label{tab:data-construction-ablation}
\small
\setlength{\tabcolsep}{3.4pt}
\renewcommand{\arraystretch}{1.02}
\resizebox{\textwidth}{!}{%
\begin{tabular}{@{}l*{12}{c}@{}}
\toprule
\multirow{2}{*}{Training Data}
& \multicolumn{3}{c}{Task Completion}
& \multicolumn{1}{c}{Motion Quality}
& \multicolumn{2}{c}{HO Interaction}
& \multicolumn{3}{c}{HS Penetration}
& \multicolumn{3}{c}{OS Penetration} \\
\cmidrule(lr){2-4}
\cmidrule(lr){5-5}
\cmidrule(lr){6-7}
\cmidrule(lr){8-10}
\cmidrule(lr){11-13}
& $T_h\downarrow$ & $T_o\downarrow$ & $S_{\%}\uparrow$
& FS$\downarrow$
& $C_{\%}\uparrow$ & $P_{\mathrm{body}}\downarrow$
& $P_{\mathrm{mean}}\downarrow$ & $P_{\mathrm{max}}\downarrow$
& $P_{f\%}\downarrow$
& $P_{\mathrm{mean}}\downarrow$ & $P_{\mathrm{max}}\downarrow$
& $P_{f\%}\downarrow$ \\
\midrule

Pseudo Occupancy~\cite{zou2026infbagel}
& 4.39 & 5.10 & 75.67
& 0.28 & 86.20 & 3.43
& 5.15 & 63.15 & 35.20
& 13.80 & 85.03 & 27.10 \\

Scene Placement (Ours)
& \textbf{4.17} & \textbf{4.55} & \textbf{82.33}
& \textbf{0.26} & \textbf{87.05} & \textbf{3.09}
& \textbf{4.65} & \textbf{58.87} & \textbf{30.10}
& \textbf{9.40} & \textbf{79.42} & \textbf{20.50} \\

\bottomrule
\end{tabular}%
}
\vspace{-0.3cm}
\end{table*}

%% file: fig/exp_2.tex
\begin{figure}[t]
\centering
\includegraphics[width=1.0\linewidth]{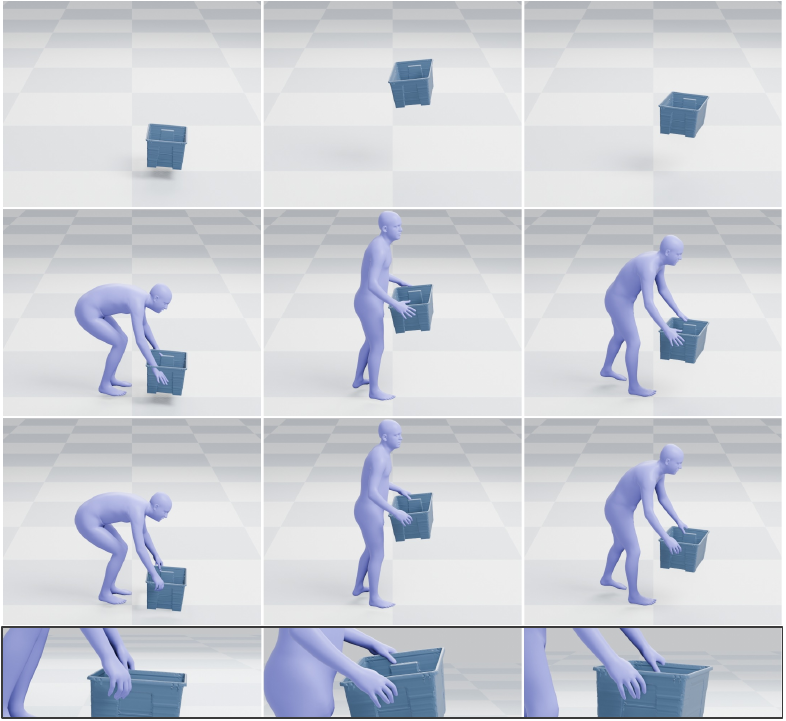}
\caption{\textbf{Qualitative results of InterWeave generation.}
Starting from a global object and human-root trajectory (top), InterWeave generates a coarse
full-body interaction (second row) and refines its articulated hand--object
contact (third row).}
\label{fig:exp_2} 
\vspace{-0.5cm}

\end{figure}

%% file: sec/6_conlcusion.tex
\section{Conclusion}
We presented \textbf{InterWeave}, a unified framework for scene-grounded HOSI
data construction and generation with articulated hands. By grounding captured
HOI motion in indoor environments, InterWeave
yields a dataset of 13,910 sequences totaling 24 hours across 54 scenes. The proposed generator coordinates
scene-scale motion and fine-grained contact through a coarse-to-fine
formulation. Experiments demonstrate improvements in task completion, scene compatibility,
and articulated contact, together with effective generalization to unseen
scenes for HOSI synthesis.

\noindent
\textbf{Limitations.}
InterWeave targets geometric validity rather than semantic scene compatibility,
and its local refiner cannot correct large Stage-I trajectory errors. Future
work will explore semantic grounding and global replanning.

%% file: sec/sup.tex
\clearpage
\appendix
\setcounter{page}{1}
\maketitlesupplementary

\setcounter{equation}{0}
\renewcommand{\theequation}{\arabic{equation}}

\setcounter{figure}{0}
\setcounter{table}{0}
\renewcommand{\thetable}{\arabic{table}}

\providecommand{\theHtable}{}
\renewcommand{\theHtable}{supp.\arabic{table}}
\providecommand{\theHequation}{}
\renewcommand{\theHequation}{supp.\arabic{equation}}

\ifdefined\resetlinenumber
  \resetlinenumber[1]
\fi

\renewcommand{\thetable}{S\arabic{table}}
\renewcommand{\theequation}{S\arabic{equation}}
\renewcommand{\thefigure}{S\arabic{figure}}

\section{Dataset Construction Details}
\label{sec:supp-dataset}

\subsection{Source Data and Preprocessing}
\label{sec:supp-source}
We use the OMOMO subset~\cite{li2023object} redistributed in InterAct~\cite{xu2025interact},
which augments the original OMOMO motions with unified SMPL-X annotations including
articulated hand poses. 
From this pool, we retain 3,584
scene-independent motions in which the manipulated object is supported by the
floor at both endpoints. This criterion excludes interactions whose endpoints
depend on a particular piece of furniture, while preserving lifting, carrying,
pushing, pulling, dragging, kicking, and object reorientation.

InterWeave comprises 54 indoor scenes from TRUMANS and
LINGO~\cite{jiang2024scaling,jiang2024autonomous}, used for data construction and training. Evaluation additionally uses 50 disjoint scenes drawn from the same two sources (\ref{sec:supp-evaluation-tasks}).  Human motion is represented by SMPL-X
body and articulated hand parameters, and object motion by a rigid pose and
canonical geometry. We convert all assets to metric Y-up coordinates and
retain the original sampling rate of 30 FPS.

\subsection{Continuous Swept-Volume Voxelization}
\label{sec:supp-swept-volume}
To efficiently evaluate many candidate scene placements, we represent the
space traversed by the human and object as swept voxel occupancies. Voxelizing
only the recorded frames may miss geometry between consecutive observations,
so we adaptively insert intermediate states according to the maximum vertex
displacement, targeting a step of approximately $2\,\mathrm{cm}$. Human vertices
and object translations are linearly interpolated, while object rotations are
interpolated in relative axis--angle space. We solid-voxelize all original and
interpolated meshes at $2\,\mathrm{cm}$ resolution and take their temporal
unions as separate human and object swept occupancies, without additional
dilation.

\subsection{Scene Representation and Placement}
\label{sec:supp-placement}
Each indoor scene is fully voxelized at $2\,\mathrm{cm}$ resolution in its
metric Y-up coordinate system. Because scenes vary in spatial extent, we retain
a scene-specific grid origin and bounds together with the occupied indices.
Voxels within $8\,\mathrm{cm}$ of the floor plane define the support set
$\mathcal S_{\mathrm{floor}}$, while the remaining occupied geometry forms the
obstacle set $\mathcal S_{\mathrm{obs}}$. We search for a gravity-preserving placement
consisting of a yaw rotation and horizontal translation,
\begin{equation}
g(\mathbf p)=\mathbf R_y(\theta)\mathbf p+\mathbf d,
\qquad
\mathbf d=[d_x,0,d_z]^\top,
\label{eq:supp-placement-transform}
\end{equation}
where $\theta\in\Theta$, with $\Theta$ comprising 12 uniformly spaced yaw
angles over $[0,2\pi)$.

\begin{figure*}[ht]
\centering
\includegraphics[width=1.0\linewidth]{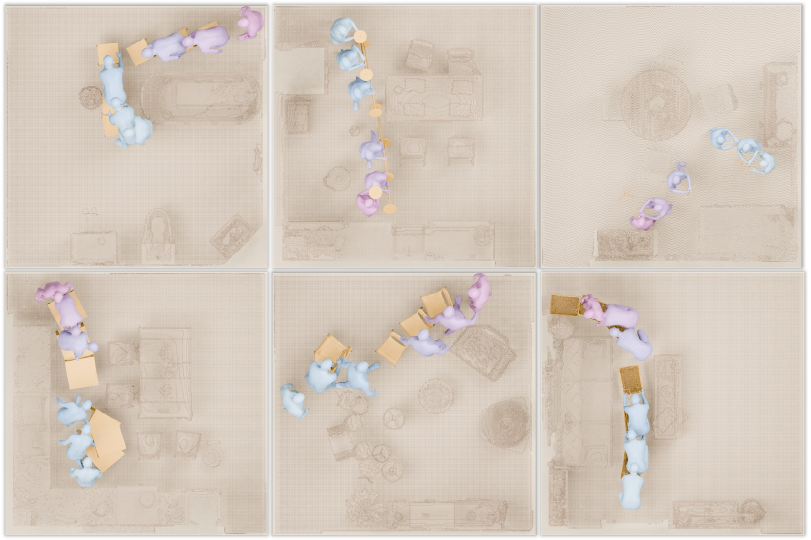}
\vspace{-0.7cm}
\caption{\textbf{Examples of scene-grounded HOSI data construction.}
Each panel shows an HOI motion placed in a selected indoor scene. Human poses
are color-coded over time, and manipulated objects are shown in yellow. }
\vspace{-0.5cm}

\end{figure*}

\noindent
\textbf{Candidate proposal.}
To avoid exhaustively testing every horizontal translation in 3D, we first
identify low-collision candidates using height-stratified 2D projections. Let
$\mathcal V=\mathcal V^h\cup\mathcal V^o$ denote the space swept by the human
and object. We divide both $\mathcal V$ and the scene obstacles into three
height bands, $[0.08,0.50)$, $[0.50,1.20)$, and $[1.20,2.40)\,$m. For a
placement $g$, we measure their projected overlap as
\begin{equation}
\label{eq:projection}
E_{\mathrm{proj}}(g)
=
\sum_{b=1}^{3}
\left|P_b\!\left(g(\mathcal V)\right)
\cap P_b(\mathcal S_{\mathrm{obs}})\right|.
\end{equation}
Here, $P_b(\cdot)$ projects occupancy in band $b$ onto the horizontal plane.
A lower $E_{\mathrm{proj}}$ indicates fewer potential collisions. We compute
this score over all translations through 2D correlation, then apply
non-maximum suppression to retain spatially distinct candidates. At most 12
candidates are kept per scene and yaw, and the best 30 per source motion
proceed to exact 3D verification.

\noindent
\textbf{Candidate verification and selection.}
To retain placements that are both physically feasible and informative for
scene-aware learning, we verify each proposal using floor support, exact 3D
collision, and local scene context. Let $\mathcal F$ denote the horizontal
footprint of the near-floor swept occupancy. We define the support and
collision ratios as
\begin{equation}
\begin{aligned}
r_{\mathrm{sup}}(g)
&=\frac{|g(\mathcal F)\cap\mathcal S_{\mathrm{floor}}|}{|\mathcal F|},\\
c_q(g)
&=\frac{|g(\mathcal V^q)\cap\mathcal S_{\mathrm{obs}}|}{|\mathcal V^q|},
\qquad q\in\{h,o\},
\end{aligned}
\label{eq:supp-placement-measures}
\end{equation}
where $r_{\mathrm{sup}}$ measures how much of the motion is supported by the
floor, and $c_q$ measures the fraction of swept occupancy intersecting scene
obstacles. We require $r_{\text{sup}} \ge 0.60$, and treat a placement as collision-free when
$c_h \le 0.001$ and $c_o \le 0.001$, allowing a negligible $0.1\%$ boundary-voxel
tolerance arising from $2\,\text{cm}$ grid discretization. Collision-free placements may still lie in open regions and provide little
scene supervision. We therefore move a $1.2\times1.2\,$m crop along the human
trajectory and assess the surrounding geometry. Requiring at least 80
scene-surface voxels in every crop prevents interactions from being placed in
largely empty regions. To further avoid geometrically uninformative regions
dominated by a single wall or floor plane, we compute a non-planarity score
from the covariance of the local surface points:
\begin{equation}
s_{\mathrm{np}}(t)
=
\frac{\lambda_3(\boldsymbol\Sigma_t)}
     {\max\!\left(\lambda_1(\boldsymbol\Sigma_t),\epsilon\right)},
\label{eq:supp-nonplanarity}
\end{equation}
where $\boldsymbol\Sigma_t$ is the covariance matrix of the surface points in
the crop and $\lambda_1\geq\lambda_2\geq\lambda_3$ are its eigenvalues. A
single plane yields $s_{\mathrm{np}}\approx0$, whereas corners and furniture
produce larger values. We require $s_{\mathrm{np}}\geq0.01$ for at least
$60\%$ of the sequence. Valid candidates are ranked by collision, support,
and geometric context, and at most four placements from distinct scenes are
retained for each source motion.

\subsection{Contact Re-annotation}
\label{sec:supp-contact-annotation}

Although the shared placement transform preserves human--object relative
geometry, we recompute contact labels from the transformed 30~FPS meshes to
ensure consistent annotations. Following the geometry-based protocol of
InterAct~\cite{xu2025interact}, we annotate object-relative contact for the left
and right hands and feet separately. Each hand uses the wrist, index-root, and
middle-root sites, while each foot uses two contact sites.
Contact distance is defined as the minimum site-to-object surface distance, and
hand velocity is measured relative to the object; both signals are smoothed with
a three-frame median filter.

We apply hysteresis to suppress contact flickering. A hand enters contact when
its distance and relative speed fall below $6\,\mathrm{cm}$ and
$2\,\mathrm{cm/frame}$ (at 30~FPS), respectively, and remains active below
$8\,\mathrm{cm}$ and $4\,\mathrm{cm/frame}$. Regardless of relative speed,
distances below $2\,\mathrm{cm}$ and $2.5\,\mathrm{cm}$ serve as hard onset and
persistence conditions. For foot--object contact, the corresponding onset and
persistence distance thresholds are $11\,\mathrm{cm}$ and $13\,\mathrm{cm}$. We
discard hand and foot contact segments shorter than three and two frames,
respectively, and fill gaps of at most two and one frames. Ambiguous transition
frames lying between the positive and negative thresholds are masked out from
contact supervision.

\subsection{Windowing and Canonicalization}
\label{sec:supp-data-splits}

Following TRUMANS~\cite{jiang2024scaling} and LINGO~\cite{jiang2024autonomous}, we extract 48-frame windows at 30 FPS with a 24-frame stride (including a final window to cover each sequence tail) and subsample every third frame to form the 16-frame, 10 FPS windows used by the model. Each window is canonicalized using
the first-frame pelvis position and root heading, and normalization statistics
are computed from the complete training corpus.
The final corpus contains 13,910 HOSI sequences, comprising 2,590,526 frames
or 24.0 hours of motion across 54 training scenes and 13 object categories.

\section{Evaluation Details}
\label{sec:supp-evaluation}

\subsection{Held-Out HOSI Tasks}
\label{sec:supp-evaluation-tasks}
The evaluation set contains 300 tasks covering six manipulable object
categories and 50 indoor scenes from TRUMANS~\cite{jiang2024scaling} and LINGO~\cite{jiang2024autonomous}, disjoint from the 54
scenes used to construct InterWeave. Each task combines an InterWeave human--object initial
state, object geometry, and language instruction with a new goal configuration
in the target scene. We retain only collision-free endpoints for which A*
search finds a valid route on the scene traversability grid.  Every method receives the same initial human and object states, scene and
object geometry, language instruction, and human and object goals. Following the official temporal resampling protocol of TRUMANS~\cite{jiang2024scaling} and LINGO~\cite{jiang2024autonomous}, generated 10 FPS motions are upsampled to 30 FPS, converted to the common metric Y-up coordinate system, and evaluated with the same body and object meshes.

\subsection{Metric Definitions}
\label{sec:supp-metrics}

All outputs are converted to a common metric coordinate system before
evaluation. Following InfBaGel~\cite{zou2026infbagel}, we report the final
human and object goal errors ($T_h$ and $T_o$) in centimeters. A sequence is
successful ($S_{\%}$) when both errors are below $10\,$cm. Foot sliding (FS)
is the mean horizontal foot displacement during ground contact, also reported
in centimeters~\cite{li2024controllable}.

\noindent
\textbf{Body-level interaction.}
We recompute contact from generated geometry rather than using model-predicted
contact labels. Contact percentage ($C_{\%}$) is the fraction of frames in
which either hand contacts the object. Human--object penetration
($P_{\mathrm{body}}$) sums the negative object-SDF depth over penetrating body
vertices and frames, reported in meters~\cite{li2024controllable,zou2026infbagel}.
For both human--scene and object--scene interaction, we follow
InfBaGel~\cite{zou2026infbagel} and report the mean and maximum per-frame
penetration-depth sums ($P_{\mathrm{mean}}$ and $P_{\mathrm{max}}$) in meters,
together with the percentage of penetrating frames ($P_{f\%}$).

\noindent
\textbf{Finger-level interaction.}
We follow HOIFHLI~\cite{wu2025human} in defining contact
coverage (CC, \%) and intersection volume
(IV, $\mathrm{cm}^3$).
We additionally evaluate temporal contact consistency using
motion deviation (MDev, mm)~\cite{fan2023arctic,xue2025guiding},
computed over contact windows detected from the generated geometry.
The same evaluation protocol is applied to all methods. Let $\Delta\mathbf h_i^t=\mathbf h_i^t-\mathbf h_i^{t-1}$ and
$\Delta\mathbf o_j^t=\mathbf o_j^t-\mathbf o_j^{t-1}$. MDev is computed as
\begin{equation}
\begin{aligned}
d(w)
&=
\frac{1}{n-m}
\sum_{t=m+1}^{n}
\left\|
\Delta\mathbf h_i^t-\Delta\mathbf o_j^t
\right\|_2,\\
\mathrm{MDev}
&=
\frac{1000}{|\mathcal W|}
\sum_{w\in\mathcal W} d(w),
\end{aligned}
\label{eq:supp-contact-deviation}
\end{equation}
MDev is reported in millimeters, with lower values indicating more consistent
relative motion and less contact sliding. All contact windows are detected
uniformly from the generated geometry for every method. Because each task
admits multiple valid motions and grasps, we omit metrics requiring paired
ground-truth correspondences.

\subsection{Baseline and Ablation Settings}
\label{sec:supp-baselines}

\paragraph{Common protocol.}
Following InfBaGel~\cite{zou2026infbagel} and HOSIG~\cite{yao2026hosig}, we
adapt representative HOI and HSI methods to the common HOSI task. All methods
are retrained on InterWeave using their released code and start from identical
human--object states. They receive the common instruction, geometry, scene,
and goals whenever supported by their native interfaces. Unless stated below,
we preserve the released architectures, objectives, and sampling procedures.

\noindent
\textbf{Baseline adaptation.}
For LINGO~\cite{jiang2024autonomous}, we add object BPS and goal conditioning
together with a rigid object-motion head, while retaining its autoregressive
generation procedure. CHOIS~\cite{li2024controllable} uses its native sparse
object-waypoint interface, with waypoints obtained from the common start and
goal using the released planner. InfBaGel~\cite{zou2026infbagel} retains its
goal-conditioned dynamic scene representation. HOSIG~\cite{yao2026hosig} and
HOIFHLI~\cite{wu2025human} retain their original hierarchical generation and
grasp-refinement pipelines.

\noindent
\textbf{Output normalization.}
LINGO, CHOIS, InfBaGel, and InterWeave Stage I do not predict articulated
fingers. For body-level evaluation, we therefore set the finger rotations of
HOSIG, HOIFHLI, and InterWeave Stage II to the same neutral pose. Finger-level
evaluation instead uses their complete articulated-hand outputs.

\noindent
\textbf{Ablation settings.}
The data ablation trains identical Stage-I models on matched sets containing
one scene condition per source motion, using either InfBaGel-style pseudo
occupancy or our scene placements. \emph{w/o DSE} replaces the four-state
dynamic crops with static binary occupancy while preserving the crop locations
and encoder. For Stage II, \emph{w/o Relation Field} removes relation
prediction and supervision; \emph{w/o Relation Denoising} retains
motion-derived relation supervision but removes the relation field from the
diffusion state; and \emph{w/o Persistent Anchors} removes anchor conditioning
and consistency supervision. Full-body refinement additionally edits the root
and lower body. The noise ablation compares a shared noise level with
hand--relation shifts $s\in\{0,-0.5,-1,-2\}$ under the same refinement scope.

\section{Additional Experimental Results}
\label{sec:supp-additional-results}

\begin{figure*}[t!]
\centering
\includegraphics[width=\textwidth]{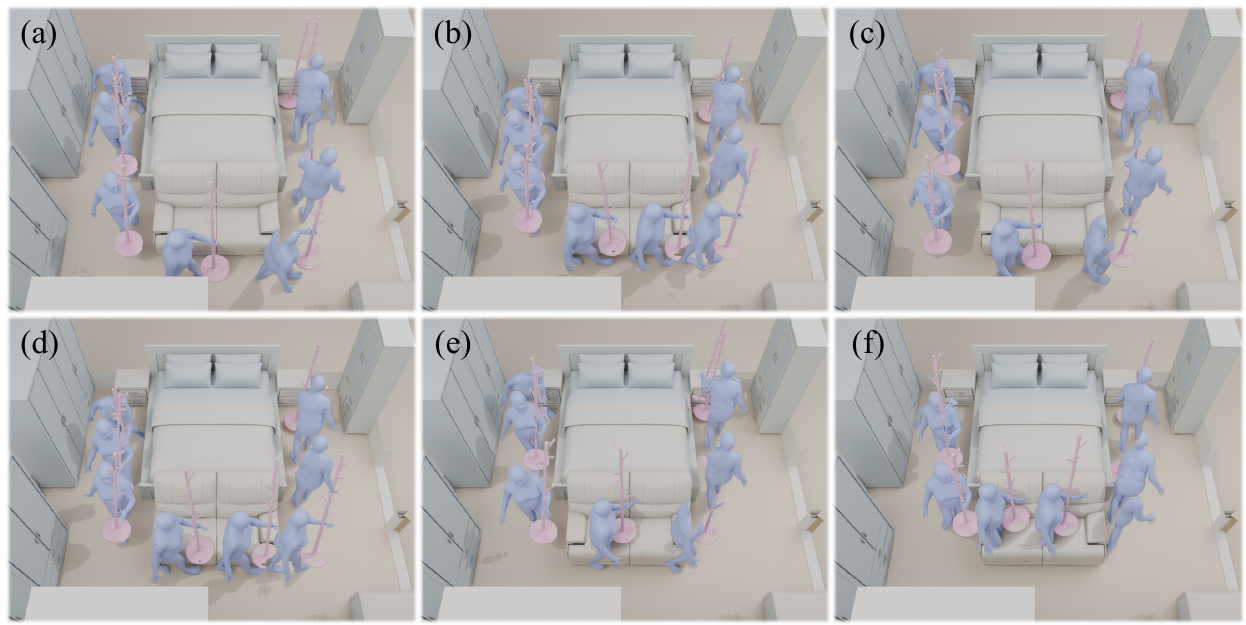}
\vspace{-0.5
cm}

\caption{\textbf{Qualitative results of InterWeave.}
Each panel visualizes a generated sequence in a held-out bedroom, in which a
person moves a clothes stand around the bed. Frames sampled uniformly over
time are overlaid to show the trajectory.}
\label{fig:supp_clothes}

\vspace{-0.3cm}
\end{figure*}

\begin{figure*}[t!]
\centering
\includegraphics[width=\textwidth]{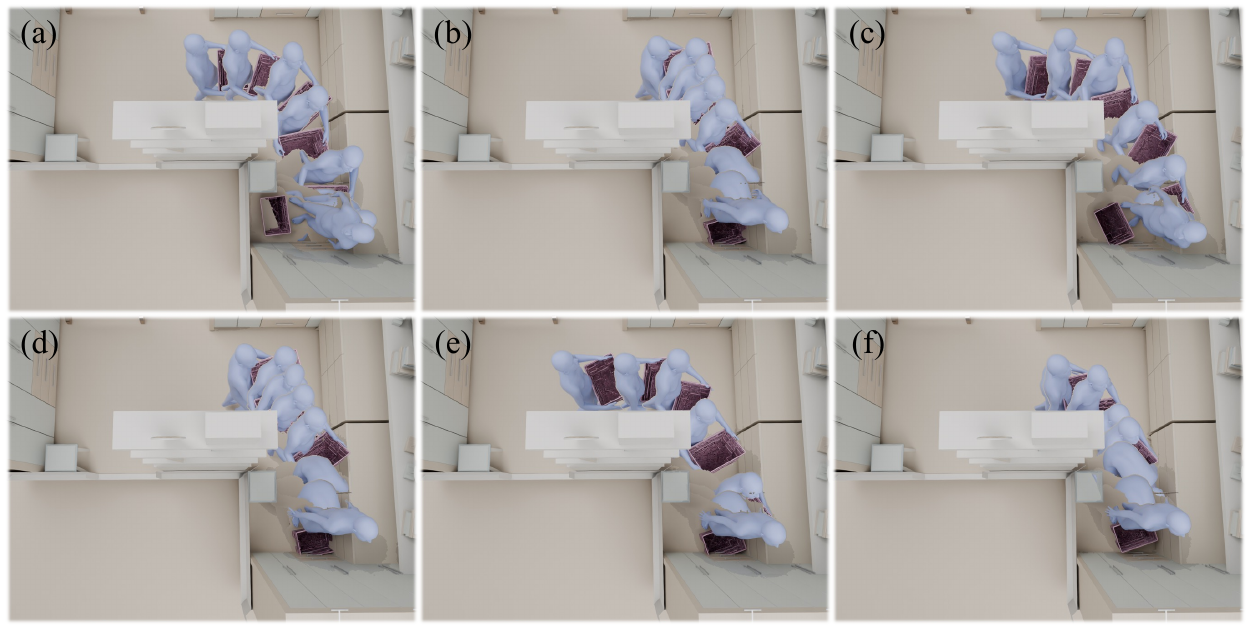}

\vspace{-0.3cm}
\caption{\textbf{Qualitative results of InterWeave.}
Each panel visualizes a generated sequence in a held-out living room, in which a
person moves a plastic box. Frames sampled uniformly over
time are overlaid to show the trajectory.}
\label{fig:supp_box}
\vspace{-0.3cm}
\end{figure*}

\begin{figure*}[t!]
\centering
\includegraphics[width=\textwidth]{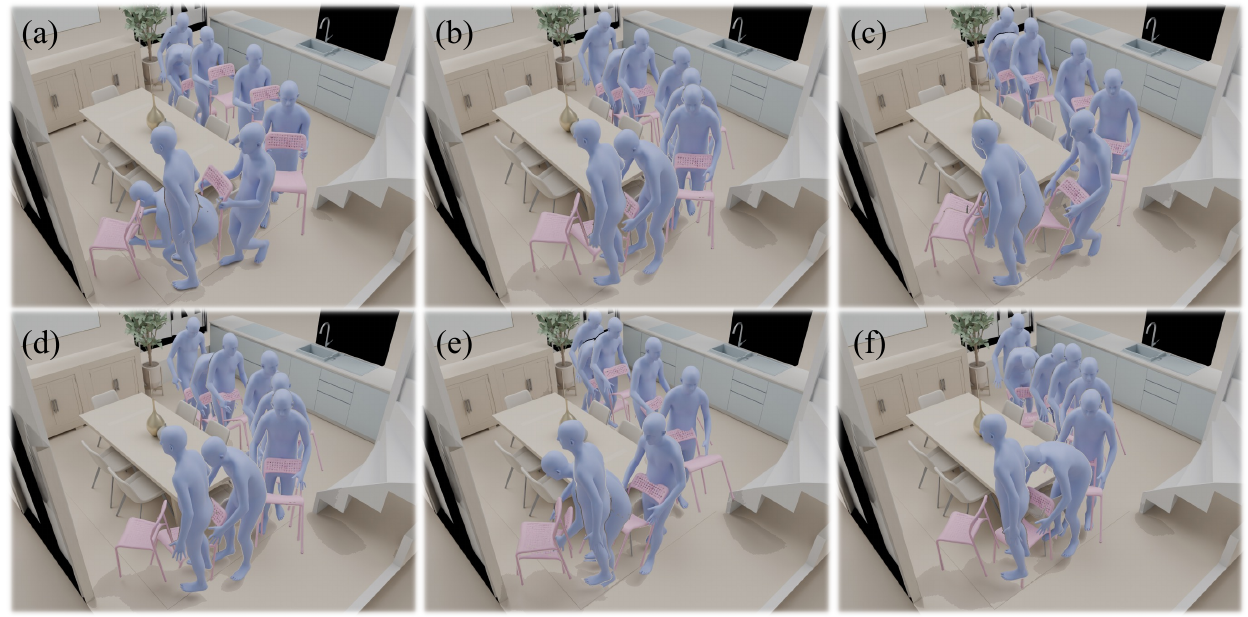}

\vspace{-0.3cm}

\caption{\textbf{Qualitative results of InterWeave.}
Each panel visualizes a generated sequence in a held-out kitchen, in which a
person moves a chair around the table. Frames sampled uniformly over
time are overlaid to show the trajectory.}
\label{fig:supp_chair}
\vspace{-0.3cm}
\end{figure*}

\subsection{Robustness Across Sampling Seeds}
\label{sec:supp-sampling-robustness}

To assess robustness to stochastic generation, we evaluate each fixed
checkpoint with five independent sampling seeds on the same 300 tasks. Task
conditions and evaluation settings are identical across runs, and the same
seed set is used for all methods and ablations. For each seed, metrics are
first aggregated over the complete benchmark; we then report their mean and
standard deviation across seeds. Each Stage-II run refines the Stage-I rollout
generated with the corresponding seed, enabling paired comparison between the
two stages. This protocol isolates sampling variability and does not measure
variation across independently trained checkpoints.
Tables~\ref{tab:supp-body-seeds} and~\ref{tab:supp-finger-seeds} revisit the
body- and finger-level comparisons under this repeated-sampling protocol.
Table~\ref{tab:supp-data-construction-ablation} applies the same protocol to the
data-construction ablation, allowing us to separate gains from scene-grounded
training data from variation introduced during sampling.

\begin{figure*}[t!]
\centering
\includegraphics[width=\textwidth]{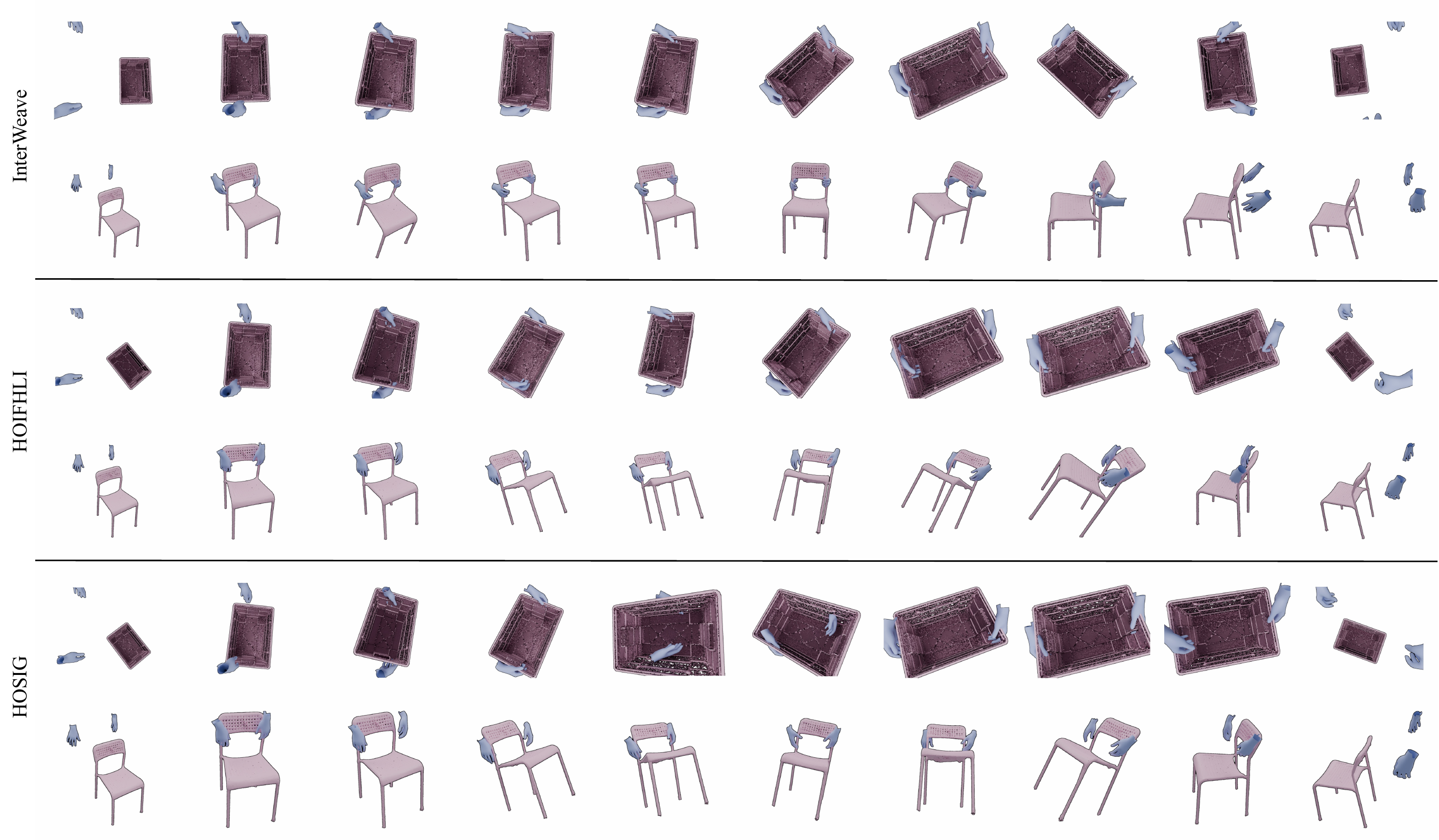}
\caption{\textbf{Qualitative comparison of hand--object interaction.}
Each pair of rows shows one method on the plastic box (top) and the chair (bottom), with frames sampled uniformly over time.}
\vspace{-0.3cm}
\label{fig:supp_hand}
\end{figure*}

\begin{figure*}[t!]
\centering
\includegraphics[width=\textwidth]{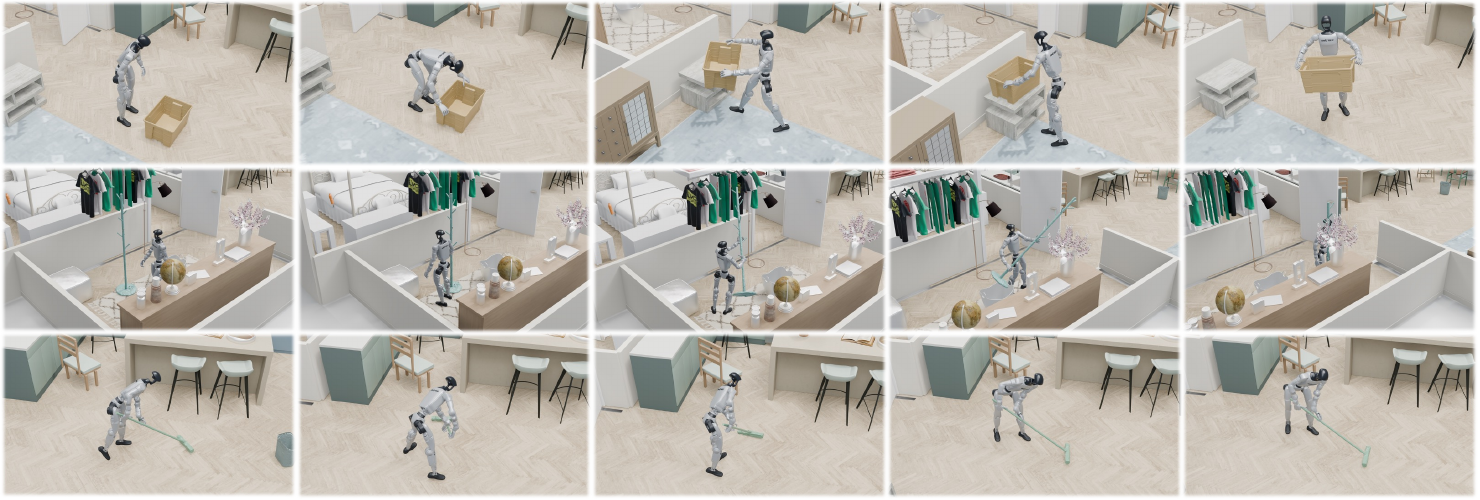}
\caption{\textbf{Humanoid motion retargeting on Unitree~G1.} InterWeave's
generated HOSI sequences are retargeted via UMR onto a
Unitree~G1 robot equipped with BrainCo dexterous hands, preserving
both obstacle-avoiding transport and coordinated bimanual contact.}
\vspace{-0.4cm}
\label{fig:supp-retarget}
\end{figure*}

\providecommand{\tabtodo}{\textcolor{red}{\bfseries ?}}
\providecommand{\seedstat}{}
\renewcommand{\seedstat}[2]{#1\,$\pm$\,#2}

\begin{table}[h]
\centering
\caption{\textbf{Finger-level contact comparison and ablation across five
sampling seeds.} We evaluate frame-wise contact geometry using CC and IV, and
temporal hand--object consistency using MDev. Entries are mean $\pm$ standard
deviation.}
\label{tab:supp-finger-seeds}
\vspace{-0.1cm}
\scriptsize
\setlength{\tabcolsep}{3.5pt}
\renewcommand{\arraystretch}{1.08}
\resizebox{\columnwidth}{!}{%
\begin{tabular}{@{}llccc@{}}
\toprule
Setting & Configuration
& CC $(\%)\uparrow$
& IV $(\mathrm{cm}^3)\downarrow$
& MDev (mm)$\downarrow$ \\
\midrule

\multirow{2}{*}{Baselines}
& HOIFHLI~\cite{wu2025human}
& \seedstat{8.42}{0.18} & \seedstat{13.19}{0.31} & \seedstat{14.08}{0.37} \\
& HOSIG~\cite{yao2026hosig}
& \seedstat{7.38}{0.21} & \seedstat{16.91}{0.42} & \seedstat{16.52}{0.44} \\
\cmidrule(lr){2-5}

\multirow{3}{*}{Relation}
& w/o Relation Field
& \seedstat{8.96}{0.16} & \seedstat{12.34}{0.27} & \seedstat{10.19}{0.31} \\
& w/o Relation Denoising
& \seedstat{9.63}{0.14} & \seedstat{10.98}{0.24} & \seedstat{9.08}{0.28} \\
& w/o Persistent Anchors
& \seedstat{10.08}{0.13} & \seedstat{10.12}{0.22} & \seedstat{11.41}{0.34} \\
\cmidrule(lr){2-5}

Scope
& Full-Body Refinement
& \seedstat{\textbf{10.93}}{0.12} & \seedstat{9.94}{0.20} & \seedstat{8.41}{0.25} \\
\cmidrule(lr){2-5}

\multirow{4}{*}{Noise}
& Shared Noise Level
& \seedstat{9.38}{0.15} & \seedstat{11.42}{0.26} & \seedstat{9.71}{0.29} \\
& $s=0$
& \seedstat{9.72}{0.14} & \seedstat{10.97}{0.24} & \seedstat{9.27}{0.27} \\
& $s=-0.5$
& \seedstat{10.31}{0.12} & \seedstat{10.13}{0.21} & \seedstat{8.38}{0.24} \\
& $s=-2$
& \seedstat{10.39}{0.13} & \seedstat{10.31}{0.23} & \seedstat{8.96}{0.26} \\

\midrule

\multicolumn{2}{@{}l}{\textbf{InterWeave (Stage II, $s=-1$)}}
& \seedstat{10.87}{0.11}
& \seedstat{\textbf{9.59}}{0.19}
& \seedstat{\textbf{7.91}}{0.22} \\

\bottomrule
\end{tabular}%
}
\vspace{-0.2cm}
\end{table}

\begin{table*}[t]
\centering
\caption{\textbf{Body-level results across five sampling seeds.}
Entries are mean $\pm$ standard deviation over the same 300 held-out tasks.}
\label{tab:supp-body-seeds}
\scriptsize
\setlength{\tabcolsep}{2.8pt}
\renewcommand{\arraystretch}{1.05}
\resizebox{\textwidth}{!}{%
\begin{tabular}{@{}l*{12}{c}@{}}
\toprule
\multirow{2}{*}{Method}
& \multicolumn{3}{c}{Task Completion}
& \multicolumn{1}{c}{Motion Quality}
& \multicolumn{2}{c}{HO Interaction}
& \multicolumn{3}{c}{HS Penetration}
& \multicolumn{3}{c}{OS Penetration} \\
\cmidrule(lr){2-4}\cmidrule(lr){5-5}\cmidrule(lr){6-7}
\cmidrule(lr){8-10}\cmidrule(lr){11-13}
& $T_h\downarrow$ & $T_o\downarrow$ & $S_{\%}\uparrow$
& FS$\downarrow$
& $C_{\%}\uparrow$ & $P_{\mathrm{body}}\downarrow$
& $P_{\mathrm{mean}}\downarrow$ & $P_{\mathrm{max}}\downarrow$ & $P_{f\%}\downarrow$
& $P_{\mathrm{mean}}\downarrow$ & $P_{\mathrm{max}}\downarrow$ & $P_{f\%}\downarrow$ \\
\midrule
LINGO~\cite{jiang2024autonomous}
& \seedstat{\textbf{3.31}}{0.07} & \seedstat{17.52}{0.31} & \seedstat{55.80}{0.56}
& \seedstat{0.48}{0.01} & \seedstat{61.41}{0.62} & \seedstat{4.79}{0.10}
& \seedstat{4.91}{0.12} & \seedstat{77.34}{2.16} & \seedstat{31.62}{0.48}
& \seedstat{24.71}{0.54} & \seedstat{195.84}{5.72} & \seedstat{31.73}{0.61} \\
CHOIS~\cite{li2024controllable}
& \seedstat{7.08}{0.16} & \seedstat{5.89}{0.14} & \seedstat{61.20}{0.73}
& \seedstat{0.38}{0.02} & \seedstat{79.51}{0.48} & \seedstat{3.59}{0.08}
& \seedstat{12.54}{0.31} & \seedstat{262.71}{6.48} & \seedstat{47.08}{0.84}
& \seedstat{13.69}{0.36} & \seedstat{122.18}{3.27} & \seedstat{24.52}{0.57} \\
InfBaGel~\cite{zou2026infbagel}
& \seedstat{5.87}{0.12} & \seedstat{6.78}{0.18} & \seedstat{80.87}{0.45}
& \seedstat{\textbf{0.21}}{0.01} & \seedstat{83.62}{0.53} & \seedstat{2.73}{0.06}
& \seedstat{4.09}{0.10} & \seedstat{54.01}{1.86} & \seedstat{30.71}{0.42}
& \seedstat{8.19}{0.21} & \seedstat{79.12}{2.34} & \seedstat{19.54}{0.38} \\
HOSIG~\cite{yao2026hosig}
& \seedstat{4.39}{0.09} & \seedstat{4.19}{0.11} & \seedstat{83.73}{0.43}
& \seedstat{0.29}{0.01} & \seedstat{90.26}{0.37} & \seedstat{2.86}{0.05}
& \seedstat{4.48}{0.13} & \seedstat{116.72}{3.41} & \seedstat{24.51}{0.39}
& \seedstat{16.71}{0.44} & \seedstat{159.35}{4.16} & \seedstat{26.03}{0.49} \\
HOIFHLI~\cite{wu2025human}
& \seedstat{4.17}{0.08} & \seedstat{4.58}{0.12} & \seedstat{84.27}{0.37}
& \seedstat{0.26}{0.01} & \seedstat{91.13}{0.42} & \seedstat{2.95}{0.07}
& \seedstat{5.76}{0.16} & \seedstat{94.21}{2.75} & \seedstat{31.36}{0.51}
& \seedstat{10.57}{0.29} & \seedstat{109.88}{3.02} & \seedstat{23.31}{0.46} \\
\midrule
InterWeave (Stage I) w/o DSE
& \seedstat{4.07}{0.10} & \seedstat{4.73}{0.13} & \seedstat{74.20}{0.61}
& \seedstat{0.28}{0.01} & \seedstat{86.09}{0.44} & \seedstat{2.64}{0.06}
& \seedstat{4.05}{0.11} & \seedstat{52.47}{1.63} & \seedstat{32.54}{0.56}
& \seedstat{8.69}{0.24} & \seedstat{79.26}{2.18} & \seedstat{18.43}{0.41} \\
InterWeave (Stage I)
& \seedstat{3.57}{0.06} & \seedstat{3.88}{0.09} & \seedstat{89.47}{0.38}
& \seedstat{0.24}{0.01} & \seedstat{88.34}{0.35} & \seedstat{2.74}{0.05}
& \seedstat{3.91}{0.09} & \seedstat{52.03}{1.48} & \seedstat{24.18}{0.37}
& \seedstat{4.27}{0.15} & \seedstat{74.21}{1.91} & \seedstat{13.36}{0.32} \\
InterWeave (Stage II) w/ FBR
& \seedstat{3.75}{0.07} & \seedstat{3.49}{0.08} & \seedstat{89.53}{0.45}
& \seedstat{0.31}{0.02} & \seedstat{\textbf{94.81}}{0.28} & \seedstat{2.53}{0.04}
& \seedstat{4.19}{0.12} & \seedstat{57.31}{1.74} & \seedstat{27.42}{0.43}
& \seedstat{4.01}{0.13} & \seedstat{68.77}{1.86} & \seedstat{12.71}{0.29} \\
\textbf{InterWeave (Stage II)}
& \seedstat{3.57}{0.06} & \seedstat{\textbf{3.39}}{0.07} & \seedstat{\textbf{90.60}}{0.37}
& \seedstat{0.24}{0.01} & \seedstat{94.57}{0.31} & \seedstat{\textbf{2.41}}{0.04}
& \seedstat{\textbf{3.79}}{0.08} & \seedstat{\textbf{50.17}}{1.36} & \seedstat{\textbf{24.16}}{0.34}
& \seedstat{\textbf{3.61}}{0.11} & \seedstat{\textbf{62.74}}{1.69} & \seedstat{\textbf{11.29}}{0.27} \\
\bottomrule
\end{tabular}%
}
\end{table*}

\providecommand{\seedstat}{}
\renewcommand{\seedstat}[2]{#1\,$\pm$\,#2}

\begin{table*}[t]
\centering
\caption{\textbf{Ablation of scene-grounded data construction.}
We train the same Stage-I model using InfBaGel-style pseudo occupancy or our
real-scene placements. All other training and evaluation settings are fixed.
Entries are mean $\pm$ standard deviation over five seeds.}
\vspace{-0.2cm}
\label{tab:supp-data-construction-ablation}
\scriptsize
\setlength{\tabcolsep}{2.8pt}
\renewcommand{\arraystretch}{1.02}
\resizebox{\textwidth}{!}{%
\begin{tabular}{@{}l*{12}{c}@{}}
\toprule
\multirow{2}{*}{Training Data}
& \multicolumn{3}{c}{Task Completion}
& \multicolumn{1}{c}{Motion Quality}
& \multicolumn{2}{c}{HO Interaction}
& \multicolumn{3}{c}{HS Penetration}
& \multicolumn{3}{c}{OS Penetration} \\
\cmidrule(lr){2-4}
\cmidrule(lr){5-5}
\cmidrule(lr){6-7}
\cmidrule(lr){8-10}
\cmidrule(lr){11-13}
& $T_h\downarrow$ & $T_o\downarrow$ & $S_{\%}\uparrow$
& FS$\downarrow$
& $C_{\%}\uparrow$ & $P_{\mathrm{body}}\downarrow$
& $P_{\mathrm{mean}}\downarrow$ & $P_{\mathrm{max}}\downarrow$
& $P_{f\%}\downarrow$
& $P_{\mathrm{mean}}\downarrow$ & $P_{\mathrm{max}}\downarrow$
& $P_{f\%}\downarrow$ \\
\midrule

Pseudo Occupancy~\cite{zou2026infbagel}
& \seedstat{4.42}{0.09}
& \seedstat{5.14}{0.12}
& \seedstat{75.53}{0.56}
& \seedstat{0.28}{0.01}
& \seedstat{86.13}{0.41}
& \seedstat{3.46}{0.07}
& \seedstat{5.19}{0.13}
& \seedstat{63.72}{1.84}
& \seedstat{35.08}{0.52}
& \seedstat{13.74}{0.31}
& \seedstat{85.61}{2.17}
& \seedstat{27.23}{0.46} \\

Scene Placement (Ours)
& \seedstat{\textbf{4.15}}{0.07}
& \seedstat{\textbf{4.58}}{0.09}
& \seedstat{\textbf{82.47}}{0.45}
& \seedstat{\textbf{0.26}}{0.01}
& \seedstat{\textbf{87.12}}{0.36}
& \seedstat{\textbf{3.07}}{0.05}
& \seedstat{\textbf{4.62}}{0.10}
& \seedstat{\textbf{58.41}}{1.52}
& \seedstat{\textbf{29.97}}{0.44}
& \seedstat{\textbf{9.36}}{0.22}
& \seedstat{\textbf{79.08}}{1.96}
& \seedstat{\textbf{20.43}}{0.35} \\

\bottomrule
\end{tabular}%
}
\vspace{-0.3cm}
\end{table*}

\noindent
\textbf{Body-level robustness.}
As shown in Table~\ref{tab:supp-body-seeds}, the ranking observed in the main
paper remains consistent across sampling seeds. InterWeave (Stage II) obtains
the highest task success and lowest object-goal error, together with the
lowest human--object penetration and strongest scene compatibility. Relative
to the strongest baseline, it reduces object-goal error by $19.1\%$ and mean object--scene
penetration by $55.9\%$. Compared with Stage I, refinement improves object
accuracy, contact, and penetration while leaving foot sliding unchanged. Its
effect on task success is comparatively modest, confirming that Stage II
primarily improves interaction quality rather than replacing the scene-level
trajectory. The standard deviations remain small relative to these gaps,
showing that the conclusions are stable across sampling seeds.

\noindent
\textbf{Finger-level robustness.}
Table~\ref{tab:supp-finger-seeds} shows a similarly consistent trend for
articulated contact. Compared with HOIFHLI, InterWeave improves CC by $2.45$
percentage points and reduces IV and MDev by $27.3\%$ and $43.8\%$,
respectively. The relation ablations preserve the progression observed in the
main paper: motion-derived relation supervision improves upon removing the
relation field entirely, while explicit relation denoising provides further
gains. Removing persistent anchors mainly increases MDev, supporting their
role in maintaining temporal surface correspondence. Full-body refinement
offers only a marginal CC gain and degrades the remaining metrics, whereas
$s=-1$ provides the best overall balance of contact and penetration.

\noindent
\textbf{Data-construction robustness.}
Table~\ref{tab:supp-data-construction-ablation} confirms that the benefit of
scene-grounded placement also persists across sampling seeds. With the same
Stage-I architecture and source motions, scene placement raises task success
by $6.94$ percentage points and reduces mean object--scene penetration by
$31.9\%$ relative to InfBaGel-style pseudo occupancy. Motion quality and
human--object contact remain similar, indicating that the improvement mainly
arises from stronger supervision by real indoor geometry rather than a change
in the underlying interaction distribution.

\subsection{Scene-Crowdedness Analysis}
\label{sec:supp-crowdedness-analysis}

We further examine whether dynamic scene encoding (DSE) becomes more important
as the available transport space becomes constrained. To avoid defining
crowdedness from a method's generated trajectory, we compute a fixed reference
path for each task. Specifically, we use A* search on the horizontal obstacle
map to connect the initial object position to its goal and uniformly resample
the resulting path. For a reference point $\mathbf z$, let
$\mathcal B(\mathbf z)$ denote a $1.2\times1.2\,$m horizontal crop spanning
$y\in[0.2,1.4)\,$m, and let $\mathcal S_{\mathrm{obs}}$ denote scene obstacles
after removing the floor. We define task crowdedness as
\begin{equation}
\rho
=
\frac{1}{|\mathcal P|}
\sum_{\mathbf z\in\mathcal P}
\frac{|\mathcal S_{\mathrm{obs}}\cap\mathcal B(\mathbf z)|}
     {|\mathcal B(\mathbf z)|},
\label{eq:supp-scene-crowdedness}
\end{equation}
where $\mathcal P$ is the resampled reference path. Thus, $\rho$ measures the
average obstacle occupancy around the intended transport corridor and is
independent of the generated motion. We sort the 300 evaluation tasks by
$\rho$ and divide them into equal low-, medium-, and high-crowdedness groups.

\begin{table*}[t]
\centering
\caption{\textbf{Effect of DSE across scene crowdedness.}
Crowdedness is computed from obstacle occupancy around a fixed reference path
and is independent of generated motion. Results are mean $\pm$ standard
deviation across five sampling seeds.}
\label{tab:supp-crowdedness-results}
\small
\setlength{\tabcolsep}{6pt}
\begin{tabular}{@{}llccccc@{}}
\toprule
Crowdedness & Method & Tasks & $T_o\downarrow$ & $S_{\%}\uparrow$ &
OS $P_{\mathrm{mean}}\downarrow$ & OS $P_{f\%}\downarrow$ \\
\midrule
\multirow{2}{*}{Low}
& Stage I w/o DSE & 100
& \seedstat{4.20}{0.09}
& \seedstat{82.40}{0.89}
& \seedstat{5.20}{0.13}
& \seedstat{12.40}{0.35} \\
& Stage I & 100
& \seedstat{\textbf{3.70}}{0.07}
& \seedstat{\textbf{91.60}}{0.55}
& \seedstat{\textbf{3.40}}{0.09}
& \seedstat{\textbf{10.80}}{0.28} \\
\midrule
\multirow{2}{*}{Medium}
& Stage I w/o DSE & 100
& \seedstat{4.65}{0.12}
& \seedstat{75.20}{0.84}
& \seedstat{8.30}{0.21}
& \seedstat{18.00}{0.43} \\
& Stage I & 100
& \seedstat{\textbf{3.85}}{0.08}
& \seedstat{\textbf{89.80}}{0.45}
& \seedstat{\textbf{4.10}}{0.11}
& \seedstat{\textbf{13.00}}{0.31} \\
\midrule
\multirow{2}{*}{High}
& Stage I w/o DSE & 100
& \seedstat{5.34}{0.16}
& \seedstat{65.00}{1.00}
& \seedstat{12.57}{0.34}
& \seedstat{24.89}{0.58} \\

& Stage I & 100
& \seedstat{\textbf{4.09}}{0.11}
& \seedstat{\textbf{87.00}}{0.71}
& \seedstat{\textbf{5.31}}{0.16}
& \seedstat{\textbf{16.28}}{0.39} \\
\bottomrule
\end{tabular}
\end{table*}

Table~\ref{tab:supp-crowdedness-results} shows that performance degrades with
increasing crowdedness for both variants, but the degradation is substantially
smaller with DSE. In the high-crowdedness group, DSE improves task success by
$22.0$ percentage points and reduces mean object--scene penetration by
$57.8\%$. The corresponding improvements are smaller in open scenes, where
static occupancy already provides sufficient guidance. This widening gap
supports the role of temporally evolving object occupancy when transporting
objects through constrained geometry.

\subsection{Long-Horizon Evaluation}
\label{sec:supp-long-horizon-evaluation}

To evaluate error accumulation during autoregressive generation, we group the
300 benchmark tasks by their prescribed sequence length. The grouping uses the
target horizon supplied to every method rather than the generated stopping
time, ensuring that all methods are evaluated on identical tasks. Sorting by
target length and splitting at the two tertiles produces short, medium, and
long groups of 100 tasks. We compare the three strongest scene-aware baselines
from the main evaluation with both stages of InterWeave and average each metric
over the same five sampling seeds used in
Sec.~\ref{sec:supp-sampling-robustness}.

\begin{table*}[t]
\centering
\caption{\textbf{Performance across generation horizons.}
Tasks are divided into three equal-sized groups by prescribed sequence length.
$C_{\%}$ and $P_{f\%}$ are pooled over all valid frames within each group.
Results are averaged over five sampling seeds.}
\label{tab:supp-long-horizon-results}
\scriptsize
\setlength{\tabcolsep}{3.5pt}
\renewcommand{\arraystretch}{1.00}
\resizebox{0.75\textwidth}{!}{%
\begin{tabular}{@{}llcccccc@{}}
\toprule
Horizon & Method & Avg. $T$ (s) & $T_o\downarrow$ & $S_{\%}\uparrow$
& FS$\downarrow$ & $C_{\%}\uparrow$ & OS $P_{f\%}\downarrow$ \\
\midrule

\multirow{5}{*}{Short}
& InfBaGel~\cite{zou2026infbagel}
& 4.2 & 5.40 & 86.00 & \textbf{0.19} & 85.80 & 13.80 \\
& HOSIG~\cite{yao2026hosig}
& 4.2 & 3.55 & 88.00 & 0.27 & 91.70 & 19.80 \\
& HOIFHLI~\cite{wu2025human}
& 4.2 & 3.88 & 89.00 & 0.24 & 92.50 & 17.50 \\
& InterWeave (Stage I)
& 4.2 & 3.45 & 92.20 & 0.22 & 89.50 & 8.90 \\
& \textbf{InterWeave (Stage II)}
& 4.2 & \textbf{3.03} & \textbf{93.80}
& 0.22 & \textbf{95.40} & \textbf{7.20} \\

\midrule

\multirow{5}{*}{Medium}
& InfBaGel~\cite{zou2026infbagel}
& 7.8 & 6.65 & 81.40 & \textbf{0.21} & 84.20 & 17.60 \\
& HOSIG~\cite{yao2026hosig}
& 7.8 & 4.10 & 84.20 & 0.29 & 90.70 & 23.80 \\
& HOIFHLI~\cite{wu2025human}
& 7.8 & 4.46 & 84.80 & 0.26 & 91.60 & 21.20 \\
& InterWeave (Stage I)
& 7.8 & 3.82 & 89.80 & 0.24 & 88.80 & 11.60 \\
& \textbf{InterWeave (Stage II)}
& 7.8 & \textbf{3.34} & \textbf{90.80}
& 0.24 & \textbf{94.90} & \textbf{9.50} \\

\midrule

\multirow{5}{*}{Long}
& InfBaGel~\cite{zou2026infbagel}
& 13.6 & 8.29 & 75.20 & \textbf{0.23} & 82.61 & 22.42 \\
& HOSIG~\cite{yao2026hosig}
& 13.6 & 4.92 & 79.00 & 0.31 & 89.56 & 29.23 \\
& HOIFHLI~\cite{wu2025human}
& 13.6 & 5.40 & 79.00 & 0.28 & 90.44 & 26.31 \\
& InterWeave (Stage I)
& 13.6 & 4.37 & 86.40 & 0.26 & 87.72 & 15.75 \\
& \textbf{InterWeave (Stage II)}
& 13.6 & \textbf{3.80} & \textbf{87.20}
& 0.26 & \textbf{94.12} & \textbf{13.58} \\

\bottomrule
\end{tabular}%
}
\end{table*}
As shown in Table~\ref{tab:supp-long-horizon-results}, performance generally
degrades as the generation horizon increases, reflecting accumulated motion
and scene-interaction errors. InterWeave remains comparatively robust: from
the short to long group, Stage II loses $6.6$ success points and its
object--scene collision frequency increases by $6.38$ points, compared with
success drops of at least $9.0$ points and collision increases of at least
$8.62$ points for the baselines. On the longest sequences, Stage II retains an
$87.2\%$ success rate and achieves the lowest object error and collision
frequency. It also consistently improves contact and scene compatibility over
Stage I across all horizons.

\subsection{Additional Qualitative Results}
\label{sec:supp-qualitative}

Figs.~\ref{fig:supp_clothes}, \ref{fig:supp_chair}, and~\ref{fig:supp_box}
present additional qualitative results of InterWeave across diverse held-out
indoor environments, including moving a clothes stand around a bed in a bedroom,
transporting a plastic box in a living room, and carrying a chair around a table
in a kitchen. Across different room layouts and object geometries, InterWeave
generates smooth, prompt-following trajectories that navigate around surrounding
furniture without scene collisions.

To further examine fine-grained contact quality, Fig.~\ref{fig:supp_hand}
compares hand--object interactions synthesized by InterWeave,
HOIFHLI~\cite{wu2025human}, and HOSIG~\cite{yao2026hosig} on the same plastic
box and chair tasks. InterWeave produces tighter, more anatomically plausible
two-handed grasps that remain consistent throughout lifting and transport,
whereas HOIFHLI and HOSIG more frequently exhibit hand--object detachment,
awkward wrist configurations, or noticeable surface penetration.

\subsection{Application to Humanoid Motion Retargeting}
\label{sec:supp-retargeting}

To demonstrate the downstream utility of InterWeave for embodied robotics, we
retarget our generated HOSI sequences onto a Unitree~G1 humanoid robot equipped
with bilateral BrainCo dexterous hands. Specifically, we adopt Unified Motion
Retargeting (UMR)~\cite{cao2026unifiedmotionretargetinghumanoids}, which establishes dense exterior point-cloud
correspondences between the generated SMPL-X human meshes and the target robot
morphology to solve constrained pose alignment while transferring hand--object
contact.

As shown in Fig.~\ref{fig:supp-retarget}, the retargeted Unitree~G1 trajectories
preserve scene-aware navigation around surrounding obstacles, coordinated
whole-body object transport, and articulated bimanual grasping with the BrainCo
dexterous hands. This qualitative demonstration indicates that InterWeave's
scene-grounded full-body and hand-level outputs can serve directly as
kinematically coherent reference motions for humanoid loco-manipulation.

\section{Model and Training Details}
\label{sec:supp-model}

\subsection{Stage-I Architecture}
\label{sec:supp-stage1-representation}

Stage I contains separate global and local Transformer denoisers with shared
condition encoders. Both backbones use a 512D hidden representation, eight
Transformer layers, and 16 attention heads. The global branch predicts the
clean root and object trajectories. These predictions are converted into a
14D root-centric descriptor containing root velocity, yaw change, root
height, and the object pose relative to the root. The local branch combines
this descriptor with the noisy local state to recover body articulation and
hand--object contact. Gradients from the local branch are stopped at the
global-to-local descriptor so that local reconstruction does not alter the
global route.
\vspace{-0.4cm}
\subsection{Dynamic Scene and Condition Encoding}
\label{sec:supp-stage1-conditioning}
Each local scene crop is horizontally centered at its reference position, spanning
$x, z \in [-0.6, 0.6]\,\text{m}$ and $y \in [0.1, 1.2]\,\text{m}$ ($1.2 \times 1.1 \times 1.2\,\text{m}$).
We extract the corresponding $60 \times 55 \times 60$ region from the $2\,\text{cm}$ scene grid and
resample it via nearest-neighbor interpolation to a $32^3$ four-state voxel grid for encoding~\cite{zou2026infbagel,yao2026hosig,jiang2024scaling,jiang2024autonomous}. A voxel takes one of four states: free space, static scene
geometry, dynamic object occupancy, or scene--object overlap. A 3D ViT divides
the grid into $8^3$ voxel patches, producing 64 patch tokens. The encoder has
six layers, 16 attention heads, a 512D hidden size, and a 1,024D feed-forward
layer, and outputs one 512D token for each crop.
Within a 16-frame motion window, we encode the current and goal regions and
three temporally aligned crops at frames 5, 10, and 15. The latter are updated
from the predicted object trajectory, exposing the local scene geometry and
the evolving object occupancy during generation. The remaining conditions are
also mapped to 512D tokens: the CLIP text feature, the
goals, and the flattened $1{,}024\times3$ object BPS representation.

\vspace{-0.4cm}

\subsection{Stage-I Diffusion and Training}
\label{sec:supp-stage1-training}

Stage I predicts the clean motion state $\mathbf X_0$ using a 500-step
diffusion process. The first two frames form a clean prefix and remain fixed
during training and sampling. The complete objective is
\begin{equation}
\begin{aligned}
\mathcal L_{\mathrm{coarse}}={}&
\mathcal L_{\mathrm{rec}}+50\mathcal L_{\mathrm{FK}}\\
&+50\mathcal L_{\mathrm{obj\text{-}kpt}}
+0.5\mathcal L_{\mathrm{wrist}}\\
&+2\mathcal L_{\mathrm{surface}}
+10\mathcal L_{\mathrm{pen}}\\
&+\mathcal L_{\mathrm{obj\text{-}vel}}
+\mathcal L_{\mathrm{foot}}.
\end{aligned}
\label{eq:supp-stage1-loss}
\end{equation}
Here, $\mathcal L_{\mathrm{rec}}$ supervises the human state, object pose, and
contact labels, while $\mathcal L_{\mathrm{FK}}$ enforces kinematic
consistency. Relative to Eq.~(6), the HOI, geometric, and temporal groups
correspond to
$0.5\mathcal L_{\mathrm{wrist}}+2\mathcal L_{\mathrm{surface}}$,
$50\mathcal L_{\mathrm{obj\text{-}kpt}}+10\mathcal L_{\mathrm{pen}}$, and
$\mathcal L_{\mathrm{obj\text{-}vel}}+\mathcal L_{\mathrm{foot}}$,
respectively. Specifically, $\mathcal L_{\mathrm{wrist}}$ supervises
wrist-to-object relative coordinates, whereas
$\mathcal L_{\mathrm{surface}}$ constrains hand--object surface distances at
contact frames. The differentiable penetration loss
$\mathcal L_{\mathrm{pen}}$ queries a precomputed scene signed distance field
at predicted human and object samples using trilinear interpolation, with a
$5\,\mathrm{mm}$ tolerance. All losses are evaluated over valid, non-prefix
frames.

We train Stage I with Adam using a constant learning rate of $10^{-4}$, a
global batch size of 1,024, and gradient clipping at 1.0. Training takes
approximately 51 hours on eight NVIDIA RTX 4090 GPUs. At inference, we use 50
deterministic DDIM steps. Each 16-frame window generates 14 new frames after
the two-frame prefix, and its final two frames initialize the next
autoregressive window.

\subsection{Stage-II Rollout Pairing and Repair Targets}
\label{sec:supp-stage2-rollouts}

Stage II is trained on free-running Stage-I rollouts to capture the correlated
motion, object, and contact errors encountered during autoregressive inference.
Each coarse window $\mathbf X^c$ is paired with its source-motion window
$\mathbf X^{gt}$ using the sequence identity and frame indices.

Repair targets are defined relative to the coarse rollout. The root and lower
body remain fixed, while the upper body, articulated hands, and object pose are
editable. The upper-body and object targets are
\begin{equation}
\begin{aligned}
\Delta\mathbf R_{t,j}^{u,*}
&=
\left(\mathbf R_{t,j}^{u,c}\right)^\top
\mathbf R_{t,j}^{u,gt},\\
\Delta\mathbf T_t^{o,*}
&=
\Pi_{\mathcal B}\!\left(
\left(\mathbf T_t^{o,c}\right)^{-1}
\mathbf T_t^{o,gt}
\right),
\end{aligned}
\label{eq:supp-repair-targets}
\end{equation}
where $\Pi_{\mathcal B}$ restricts the object correction to a local trust
region. Since Stage I does not generate articulated fingers, the hand target
is denoised from a neutral pose. The clean relation-field target is recomputed
from the aligned repair target so that its geometric supervision is consistent
with the preserved Stage-I trajectory. Persistent anchors are instead
extracted from $\mathbf X^c$ and used as fixed conditioning during both
training and inference.

\subsection{Relation Field and Persistent Anchors}
\label{sec:supp-relation-field}

The relation field captures instantaneous hand--surface geometry, whereas
persistent anchors preserve surface correspondence throughout sustained
contact. We represent the two hands using 12 semantic sites, comprising one
palm and five fingertips per hand, and sample $K=256$ oriented points
$\{(\mathbf q_j,\mathbf n_j)\}_{j=1}^{K}$ from the canonical object surface.
For hand site $i$, its object-local position is
$\mathbf p_{t,i}^{o}=(\mathbf R_t^o)^\top
(\mathbf p_{t,i}-\mathbf t_t^o)$. Its relation to surface sample $j$ is
\begin{equation}
\begin{aligned}
\mathbf D_t(i,j)
&=\mathbf q_j-\mathbf p_{t,i}^{o},\\
\mathbf A_t(i,j)
&=\mathbf n_j^\top\mathbf D_t(i,j),\\
\mathbf C_t(i,j)
&=2\sigma\!\left(
\frac{0.025-\lVert\mathbf D_t(i,j)\rVert_2}{0.010}
\right)-1,
\end{aligned}
\label{eq:supp-relation-components}
\end{equation}
where the components encode relative offset, signed normal displacement, and
smooth proximity, respectively. We normalize $\mathbf D_t$ and $\mathbf A_t$
by $0.5\,\mathrm{m}$ and clip them to $[-2,2]$. Their concatenation with
$\mathbf C_t$ forms
$\mathcal R_t\in\mathbb R^{12\times K\times5}$.

Framewise relations alone do not identify the same contacted surface region
over time. Persistent anchors are therefore constructed exclusively from the
coarse rollout $\mathbf X^c$. For each contact episode $e$, let
$\mathbf D_t^c$ denote the hand--surface offsets computed from $\mathbf X^c$.
We define the nearest-surface distance and select the closest reference frame
as
\begin{equation}
d_{t,i}^c
=
\min_j\lVert\mathbf D_t^c(i,j)\rVert_2,
\qquad
t_e^*
=
\arg\min_{t\in e}\min_i d_{t,i}^c.
\label{eq:supp-anchor-frame}
\end{equation}
Let $d_e^{\min}=\min_i d_{t_e^*,i}^c$. A site is active if
$d_{t_e^*,i}^c\leq d_e^{\min}+15\,\mathrm{mm}$ and is assigned its nearest
surface sample at $t_e^*$ as an object-local anchor. We encode it as
$\mathbf a_{e,i}=
[\mathbf q_{e,i}^{\mathrm{anchor}}/0.5,m_{e,i}]
\in\mathbb R^4$, where $m_{e,i}$ is the activity mask. Anchors remain fixed
throughout the episode and are shared across overlapping windows.

During training, annotated hand-contact labels determine only the temporal
extent of each episode; the reference frame, active sites, and surface anchors
are all obtained from $\mathbf X^c$. At inference, contact episodes are
detected from the same coarse geometry using distance-based hysteresis, after
which the anchor construction is identical.

\subsection{Stage-II Relation--Motion Denoising}
\label{sec:supp-stage2-denoising}
Operating on the 30 FPS upsampled Stage-I rollouts, Stage II jointly denoises contact-related motion and hand--object relations.
Its clean refinement state is
\begin{equation}
\mathbf X_0^r=
\left[
\Delta\boldsymbol\theta^u;
\Delta\mathbf o;
\boldsymbol\theta^{\mathrm{hand}};
\mathcal R
\right],
\label{eq:supp-refinement-state}
\end{equation}
where the four groups represent upper-body corrections, object-pose residuals,
articulated hand rotations, and the relation field. The human root and lower
body remain fixed.

A single Transformer processes object, upper-body, finger-chain, and
relation-site tokens. Relation tokens encode the noisy and coarse relation
fields together with object-surface geometry, while persistent anchors are
introduced through a learned gate. Fingertip and palm relations are routed to
the corresponding finger-chain and wrist tokens, and their aggregation
conditions the object token. The denoiser further attends to the Stage-I
rollout, local scene features, and object geometry.

To allow larger corrections for contact-related variables, we shift the
500-step cosine schedule separately for each group:
\begin{equation}
\bar\alpha_n^{(m)}
=
\sigma\!\left(
\operatorname{logit}(\bar\alpha_n^{\mathrm{base}})
+s_m
\right).
\label{eq:supp-group-noise}
\end{equation}
We use $s_u=s_o=0$ for the upper-body and object groups and
$s_h=s_\rho=-1$ for the hand and relation groups. The latter share the same
timestep, $n_\rho=n_h$, to synchronize hand articulation and contact geometry.
All editable groups are jointly updated during DDIM sampling.

\subsection{Stage-II Objective and Optimization}
\label{sec:supp-stage2-objective}

We train the refiner with complementary supervision on the editable motion
state, hand--object relations, persistent anchors, and reconstructed geometry:
\begin{equation}
\mathcal L_{\mathrm{ref}}
=
\mathcal L_{\mathrm{state}}
+\mathcal L_{\mathrm{rel}}
+4\mathcal L_{\mathrm{anc}}
+0.25\gamma_e\mathcal L_{\mathrm{geo}}.
\label{eq:supp-stage2-loss}
\end{equation}
We use $\gamma_e=\min(1,(e+1)/5)$ to introduce mesh-level supervision
gradually during the first five epochs. The motion-state objective is
\begin{equation}
\begin{aligned}
\mathcal L_{\mathrm{state}}={}&
\mathcal L_u
+0.5\mathcal L_o
+2\mathcal L_h\\
&+0.5\mathcal L_u^{\mathrm{geo}}
+0.5\mathcal L_o^{\mathrm{trans}}\\
&+0.25\mathcal L_o^{\mathrm{geo}}
+0.75\mathcal L_h^{\mathrm{geo}}\\
&+0.5\mathcal L_{\mathrm{contact}}
+0.25\mathcal L_{\mathrm{vel}}\\
&+0.10\mathcal L_{\mathrm{acc}}
+0.02\mathcal L_{\mathrm{reg}}.
\end{aligned}
\label{eq:supp-state-loss}
\end{equation}
The first line reconstructs the upper-body, object, and articulated-hand
states, the second supervises their reconstructed geometry, and the final line
regularizes contact, temporal smoothness, and correction magnitude.

The relation objective combines direct field reconstruction with consistency
between the predicted relations and refined geometry:
\begin{equation}
\begin{aligned}
\mathcal L_{\mathrm{rel}}={}&
\mathcal L_{R\text{-}x_0}
+2\mathcal L_{\mathrm{cons}}
+0.5\mathcal L_{\mathrm{site}}\\
&+4\mathcal L_{\mathrm{gap}}
+4\mathcal L_{\mathrm{slip}}
+\mathcal L_{\mathrm{stick}}
+0.5\mathcal L_{\mathrm{topo}}.
\end{aligned}
\label{eq:supp-relation-loss}
\end{equation}
Here, $\mathcal L_{\mathrm{cons}}$ compares the predicted relation field with
the field recomputed from the refined hands and object. The remaining terms
supervise object-local hand sites, contact gaps, contact stability, and the
relative organization of the semantic sites. The same coarse-derived anchors used to condition the denoiser serve as the
fixed references in the anchor-consistency loss.

For active anchors, we define the object-local deviation and its
confidence-weighted average as
\begin{equation}
\begin{aligned}
d_{t,i}^{\mathrm{anc}}
&=
\left\|
\widehat{\mathbf p}_{t,i}^{o}
-\mathbf q_{t,i}^{\mathrm{anchor}}
\right\|_2,\\
\mathcal L_{\mathrm{anc}}
&=
\frac{
\sum_{t,i}m_{t,i}w_{t,i}d_{t,i}^{\mathrm{anc}}
}{
\sum_{t,i}m_{t,i}w_{t,i}+\epsilon
}.
\end{aligned}
\label{eq:supp-anchor-loss}
\end{equation}
Here, $m_{t,i}$ and $w_{t,i}$ denote anchor activity and contact confidence.
The mesh-level term $\mathcal L_{\mathrm{geo}}$ further penalizes hand-vertex
error, contact gaps, hand--object and scene penetration, and grasp
instability.
We train Stage II with AdamW for 40 epochs on eight GPUs using a global batch
size of 128. Mixed-precision training and gradient clipping are used
throughout optimization.

%% file: main.bib
@String(CVPR= {IEEE Conf. Comput. Vis. Pattern Recog.})

@String(ICCV= {Int. Conf. Comput. Vis.})

@String(TOG= {ACM Trans. Graph.})

@String(ICLR = {Int. Conf. Learn. Represent.})

@String(AAAI = {AAAI})

@String(CVPRW= {IEEE Conf. Comput. Vis. Pattern Recog. Worksh.})

@String(CVPR  = {CVPR})

@String(ICCV  = {ICCV})

@String(TOG   = {ACM TOG})

@String(ICLR  = {ICLR})

@String(CVPRW= {CVPRW})

@inproceedings{xu2025interact,
  title={Interact: Advancing large-scale versatile 3d human-object interaction generation},
  author={Xu, Sirui and Li, Dongting and Zhang, Yucheng and Xu, Xiyan and Long, Qi and Wang, Ziyin and Lu, Yunzhi and Dong, Shuchang and Jiang, Hezi and Gupta, Akshat and others},
  booktitle={2025 IEEE/CVF Conference on Computer Vision and Pattern Recognition (CVPR)},
  pages={7048--7060},
  year={2025},
  organization={IEEE}
}

@article{li2023object,
  title={Object motion guided human motion synthesis},
  author={Li, Jiaman and Wu, Jiajun and Liu, C Karen},
  journal={ACM Transactions on Graphics (TOG)},
  volume={42},
  number={6},
  pages={1--11},
  year={2023},
  publisher={ACM, New York, NY, USA}
}

@article{geng2025unihm,
  title={UniHM: Universal Human Motion Generation with Object Interactions in Indoor Scenes},
  author={Geng, Zichen and Hayder, Zeeshan and Liu, Wei and Mian, Ajmal},
  journal={arXiv preprint arXiv:2505.12774},
  year={2025}
}

@inproceedings{xue2025guiding,
  title={Guiding human-object interactions with rich geometry and relations},
  author={Xue, Mengqing and Liu, Yifei and Guo, Ling and Huang, Shaoli and Ding, Changxing},
  booktitle={2025 IEEE/CVF Conference on Computer Vision and Pattern Recognition (CVPR)},
  pages={22714--22723},
  year={2025},
  organization={IEEE}
}

@inproceedings{wang2026unleashing,
      title = {Unleashing Guidance Without Classifiers for Human-Object Interaction Animation},
      author = {Wang, Ziyin and Xu, Sirui and Guo, Chuan and Zhou, Bing and Gong, Jiangshan and Wang, Jian and Wang, Yu-Xiong and Gui, Liang-Yan},
      booktitle = {ICLR},
      year = {2026}
    }

@inproceedings{taheri2020grab,
  title={GRAB: A dataset of whole-body human grasping of objects},
  author={Taheri, Omid and Ghorbani, Nima and Black, Michael J and Tzionas, Dimitrios},
  booktitle={European conference on computer vision},
  pages={581--600},
  year={2020},
  organization={Springer}
}

@misc{cao2026unifiedmotionretargetinghumanoids,
  title={Unified Motion Retargeting for Humanoids with Learned Point Cloud Correspondence},
  author={Hanyang Cao and Yuetong Fang and Taesoo Kwon and Runyi Yu and Ji Ma and Jing Tan and Yangchen Zhou and Baoze Du and Yi Gu and Yukang Gao and Ruoli Dai and Lei Han and Renjing Xu},
  year={2026},
  eprint={2609.02134},
  archivePrefix={arXiv},
  primaryClass={cs.RO},
  url={https://arxiv.org/abs/2609.02134},
}

@inproceedings{pavlakos2019expressive,
  title={Expressive body capture: 3d hands, face, and body from a single image},
  author={Pavlakos, Georgios and Choutas, Vasileios and Ghorbani, Nima and Bolkart, Timo and Osman, Ahmed AA and Tzionas, Dimitrios and Black, Michael J},
  booktitle={Proceedings of the IEEE/CVF conference on computer vision and pattern recognition},
  pages={10975--10985},
  year={2019}
}

@inproceedings{radford2021learning,
  title={Learning transferable visual models from natural language supervision},
  author={Radford, Alec and Kim, Jong Wook and Hallacy, Chris and Ramesh, Aditya and Goh, Gabriel and Agarwal, Sandhini and Sastry, Girish and Askell, Amanda and Mishkin, Pamela and Clark, Jack and others},
  booktitle={International conference on machine learning},
  pages={8748--8763},
  year={2021},
  organization={PmLR}
}

@inproceedings{li2023gendexgrasp,
  title={Gendexgrasp: Generalizable dexterous grasping},
  author={Li, Puhao and Liu, Tengyu and Li, Yuyang and Geng, Yiran and Zhu, Yixin and Yang, Yaodong and Huang, Siyuan},
  booktitle={2023 IEEE international conference on robotics and automation (ICRA)},
  pages={8068--8074},
  year={2023},
  organization={IEEE}
}

@inproceedings{jiang2021hand,
  title={Hand-object contact consistency reasoning for human grasps generation},
  author={Jiang, Hanwen and Liu, Shaowei and Wang, Jiashun and Wang, Xiaolong},
  booktitle={2021 IEEE/CVF International Conference on Computer Vision (ICCV)},
  pages={11087--11096},
  year={2021},
  organization={IEEE}
}

@inproceedings{bhatnagar2022behave,
  title={Behave: Dataset and method for tracking human object interactions},
  author={Bhatnagar, Bharat Lal and Xie, Xianghui and Petrov, Ilya A and Sminchisescu, Cristian and Theobalt, Christian and Pons-Moll, Gerard},
  booktitle={2022 IEEE/CVF Conference on Computer Vision and Pattern Recognition (CVPR)},
  pages={15914--15925},
  year={2022},
  organization={IEEE}
}

@inproceedings{fan2023arctic,
  title={ARCTIC: A dataset for dexterous bimanual hand-object manipulation},
  author={Fan, Zicong and Taheri, Omid and Tzionas, Dimitrios and Kocabas, Muhammed and Kaufmann, Manuel and Black, Michael J and Hilliges, Otmar},
  booktitle={2023 IEEE/CVF Conference on Computer Vision and Pattern Recognition (CVPR)},
  pages={12943--12954},
  year={2023},
  organization={IEEE}
}

@article{ji2026hiphi,
  title={HiPHI: A Large-Scale Benchmark for High-Precision Human Motion and Object-Interaction},
  author={Ji, Jiahao and Ma, Ji and Zhang, Runhan and Yu, Runyi and Wang, Wenjia and Chi, Weiheng and Peng, Qianqian and Yan, Weichao and Gu, Yongfei and Tian, Ye and others},
  journal={arXiv preprint arXiv:2608.16222},
  year={2026}
}

@inproceedings{huang2022intercap,
  title={InterCap: Joint markerless 3D tracking of humans and objects in interaction},
  author={Huang, Yinghao and Taheri, Omid and Black, Michael J and Tzionas, Dimitrios},
  booktitle={DAGM German Conference on Pattern Recognition},
  pages={281--299},
  year={2022},
  organization={Springer}
}

@inproceedings{xu2023interdiff,
  title={Interdiff: Generating 3d human-object interactions with physics-informed diffusion},
  author={Xu, Sirui and Li, Zhengyuan and Wang, Yu-Xiong and Gui, Liang-Yan},
  booktitle={2023 IEEE/CVF International Conference on Computer Vision (ICCV)},
  pages={14882--14894},
  year={2023},
  organization={IEEE}
}

@inproceedings{prokudin2019efficient,
  title={Efficient learning on point clouds with basis point sets},
  author={Prokudin, Sergey and Lassner, Christoph and Romero, Javier},
  booktitle={2019 IEEE/CVF International Conference on Computer Vision Workshop (ICCVW)},
  pages={3072--3081},
  year={2019},
  organization={IEEE}
}

@inproceedings{peng2025hoi,
  title={Hoi-diff: Text-driven synthesis of 3d human-object interactions using diffusion models},
  author={Peng, Xiaogang and Xie, Yiming and Wu, Zizhao and Jampani, Varun and Sun, Deqing and Jiang, Huaizu},
  booktitle={2025 IEEE/CVF Conference on Computer Vision and Pattern Recognition Workshops (CVPRW)},
  pages={2869--2879},
  year={2025},
  organization={IEEE}
}

@article{rempe2026kimodo,
  title={Kimodo: Scaling controllable human motion generation},
  author={Rempe, Davis and Petrovich, Mathis and Yuan, Ye and Zhang, Haotian and Peng, Xue Bin and Jiang, Yifeng and Wang, Tingwu and Iqbal, Umar and Minor, David and de Ruyter, Michael and others},
  journal={arXiv preprint arXiv:2603.15546},
  year={2026}
}

@article{li2026pami,
  title={PAMI: Part Anchored Motion for Text to Human-Object Interaction Generation},
  author={Li, Chuqiao and Xie, Xianghui and Cao, Yong and Geiger, Andreas and Pons-Moll, Gerard},
  journal={arXiv preprint arXiv:2609.38466},
  year={2026}
}

@inproceedings{zhao2023synthesizing,
  title={Synthesizing diverse human motions in 3d indoor scenes},
  author={Zhao, Kaifeng and Zhang, Yan and Wang, Shaofei and Beeler, Thabo and Tang, Siyu},
  booktitle={2023 IEEE/CVF International Conference on Computer Vision (ICCV)},
  pages={14692--14703},
  year={2023},
  organization={IEEE}
}

@inproceedings{hassan2019resolving,
  title={Resolving 3D human pose ambiguities with 3D scene constraints},
  author={Hassan, Mohamed and Choutas, Vasileios and Tzionas, Dimitrios and Black, Michael J},
  booktitle={Proceedings of the IEEE/CVF international conference on computer vision},
  pages={2282--2292},
  year={2019}
}

@inproceedings{zhang2020place,
  title={PLACE: Proximity learning of articulation and contact in 3D environments},
  author={Zhang, Siwei and Zhang, Yan and Ma, Qianli and Black, Michael J and Tang, Siyu},
  booktitle={2020 International Conference on 3D Vision (3DV)},
  pages={642--651},
  year={2020},
  organization={IEEE}
}

@inproceedings{hassan2021populating,
  title={Populating 3D scenes by learning human-scene interaction},
  author={Hassan, Mohamed and Ghosh, Partha and Tesch, Joachim and Tzionas, Dimitrios and Black, Michael J},
  booktitle={Proceedings of the IEEE/CVF Conference on Computer Vision and Pattern Recognition},
  pages={14708--14718},
  year={2021}
}

@inproceedings{jung2026decoupled,
  title={Decoupled generative modeling for human-object interaction synthesis},
  author={Jung, Hwanhee and Lee, Seunggwan and Yoon, Jeongyoon and Kim, SeungHyeon and Nam, Giljoo and Huang, Qixing and Kim, Sangpil},
  booktitle={Proceedings of the IEEE/CVF Conference on Computer Vision and Pattern Recognition},
  pages={2253--2263},
  year={2026}
}

@article{li2026world2hosi,
  title={World2HOSI: A Multi-Expert Harness for Long-Horizon Human-Object-Scene Interaction Generation},
  author={Li, Jiushu and Wang, Haoran and Liu, Yumeng and Dou, Zhiyang and Liu, Yuan and Ma, Yuexin and Lin, Cheng},
  journal={arXiv preprint arXiv:2610.27725},
  year={2026}
}

@article{zhao2026ardy,
  title={ARDY: Autoregressive Diffusion with Hybrid Representation for Interactive Human Motion Generation},
  author={Zhao, Kaifeng and Petrovich, Mathis and Zhang, Haotian and Wang, Tingwu and Tang, Siyu and Rempe, Davis},
  journal={arXiv preprint arXiv:2607.08741},
  year={2026}
}

@inproceedings{yao2026hosig,
  title={Hosig: Full-body human-object-scene interaction generation with hierarchical scene perception},
  author={Yao, Wei and Sun, Yunlian and Zhang, Hongwen and Liu, Yebin and Tang, Jinhui},
  booktitle={Proceedings of the AAAI Conference on Artificial Intelligence},
  volume={40},
  number={14},
  pages={11901--11909},
  year={2026}
}

@inproceedings{lu2025humoto,
  title={Humoto: A 4d dataset of mocap human object interactions},
  author={Lu, Jiaxin and Huang, Chun-Hao Paul and Bhattacharya, Uttaran and Huang, Qixing and Zhou, Yi},
  booktitle={2025 IEEE/CVF International Conference on Computer Vision (ICCV)},
  pages={10886--10897},
  year={2025},
  organization={IEEE}
}

@article{lei2026mamhoi,
  title={MAMHOI: Factorizing Scene-Aware Human-Object Interaction through Affordances},
  author={Lei, Mingyuan and Sung, Yoonchang and Cham, Tat-Jen},
  journal={arXiv preprint arXiv:2610.12416},
  year={2026}
}

@inproceedings{jiang2024scaling,
  title={Scaling up dynamic human-scene interaction modeling},
  author={Jiang, Nan and Zhang, Zhiyuan and Li, Hongjie and Ma, Xiaoxuan and Wang, Zan and Chen, Yixin and Liu, Tengyu and Zhu, Yixin and Huang, Siyuan},
  booktitle={2024 IEEE/CVF Conference on Computer Vision and Pattern Recognition (CVPR)},
  pages={1737--1747},
  year={2024},
  organization={IEEE}
}

@article{zou2026infbagel,
  title={InfBaGel: Human-Object-Scene Interaction Generation with Dynamic Perception and Iterative Refinement},
  author={Zou, Yude and Gong, Junji and Gao, Xing and Li, Zixuan and Chen, Tianxing and Zheng, Guanjie},
  journal={arXiv preprint arXiv:2604.04843},
  year={2026}
}

@inproceedings{jiang2024autonomous,
  title={Autonomous character-scene interaction synthesis from text instruction},
  author={Jiang, Nan and He, Zimo and Wang, Zi and Li, Hongjie and Chen, Yixin and Huang, Siyuan and Zhu, Yixin},
  booktitle={SIGGRAPH Asia 2024 Conference Papers},
  pages={1--11},
  year={2024}
}

@article{dosovitskiy2020image,
  title={An image is worth 16x16 words: Transformers for image recognition at scale},
  author={Dosovitskiy, Alexey},
  journal={arXiv preprint arXiv:2010.11929},
  year={2020}
}

@inproceedings{li2024controllable,
  title={Controllable human-object interaction synthesis},
  author={Li, Jiaman and Clegg, Alexander and Mottaghi, Roozbeh and Wu, Jiajun and Puig, Xavier and Liu, C Karen},
  booktitle={European Conference on Computer Vision},
  pages={54--72},
  year={2024},
  organization={Springer}
}

@inproceedings{diller2024cg,
  title={Cg-hoi: Contact-guided 3d human-object interaction generation},
  author={Diller, Christian and Dai, Angela},
  booktitle={2024 IEEE/CVF Conference on Computer Vision and Pattern Recognition (CVPR)},
  pages={19888--19901},
  year={2024},
  organization={IEEE}
}

@inproceedings{wu2025human,
  title={Human-object interaction from human-level instructions},
  author={Wu, Zhen and Li, Jiaman and Xu, Pei and Liu, C Karen},
  booktitle={2025 IEEE/CVF International Conference on Computer Vision (ICCV)},
  pages={11176--11186},
  year={2025},
  organization={IEEE}
}

@inproceedings{hassan2021stochastic,
  title={Stochastic scene-aware motion prediction},
  author={Hassan, Mohamed and Ceylan, Duygu and Villegas, Ruben and Saito, Jun and Yang, Jimei and Zhou, Yi and Black, Michael J},
  booktitle={Proceedings of the IEEE/CVF International Conference on Computer Vision},
  pages={11374--11384},
  year={2021}
}

@inproceedings{zhao2022compositional,
  title={Compositional human-scene interaction synthesis with semantic control},
  author={Zhao, Kaifeng and Wang, Shaofei and Zhang, Yan and Beeler, Thabo and Tang, Siyu},
  booktitle={European Conference on Computer Vision},
  pages={311--327},
  year={2022},
  organization={Springer}
}

@article{wang2022humanise,
  title={Humanise: Language-conditioned human motion generation in 3d scenes},
  author={Wang, Zan and Chen, Yixin and Liu, Tengyu and Zhu, Yixin and Liang, Wei and Huang, Siyuan},
  journal={Advances in Neural Information Processing Systems},
  volume={35},
  pages={14959--14971},
  year={2022}
}
